\documentclass[11pt]{article}

\usepackage[letterpaper,margin=1in]{geometry}
\usepackage[T1]{fontenc}
\usepackage{lmodern}
\usepackage{microtype}
\usepackage{amsmath,amssymb}
\usepackage{graphicx}
\usepackage[round,authoryear]{natbib}
\usepackage[font=small,labelfont=bf]{caption}
\usepackage{placeins}
\usepackage{enumitem}
\renewcommand{\topfraction}{0.9}\renewcommand{\textfraction}{0.1}\renewcommand{\floatpagefraction}{0.8}
\usepackage{booktabs}
\usepackage{float}
\usepackage{wrapfig}
\usepackage{multirow}
\usepackage{xspace}
\usepackage{xcolor}
\usepackage{tikz}
\definecolor{badge}{RGB}{200,50,60}
\DeclareRobustCommand{\badge}[1]{\tikz[baseline=(b.base)]\node[circle,fill=badge,inner sep=0pt,minimum size=1.15em,
  text=white,font=\sffamily\bfseries\scriptsize](b){#1};}
\newcommand{\mdc}{\texttt{GRAFF}\xspace}
\newcommand{\unetr}{\texttt{UNETR}\xspace}
\newcommand{\dpt}{\texttt{DPT}\xspace}
\newcommand{\unet}{\texttt{U-Net}\xspace}
\newcommand{\nnfvit}{\texttt{nnF-ViT}\xspace}
\newcommand{\nnfcnn}{\texttt{nnF-CNN}\xspace}
\newcommand{\spectre}{\texttt{SPECTRE}\xspace}
\newcommand{\voxelfm}{\texttt{VoxelFM}\xspace}
\newcommand{\voxforge}{\texttt{VoxForge}\xspace}
\newcommand{\triad}{\texttt{Triad}\xspace}
\newcommand{\noimg}{(tokens only)\xspace}
\newcommand{\sig}{$^{*}$}
\usepackage{colortbl}
\usepackage[varqu,scaled=0.95]{zi4}
\usepackage{listings}
\definecolor{codebg}{HTML}{F7F6F3}
\definecolor{codekw}{HTML}{1F4E9A}
\definecolor{codecm}{HTML}{6B7A6B}
\definecolor{codestr}{HTML}{A3412F}
\definecolor{codefn}{HTML}{7A3E9D}
\definecolor{codeln}{HTML}{A8A39A}
\lstdefinestyle{pytorch}{language=Python, basicstyle=\ttfamily\fontsize{7.4}{9.0}\selectfont, columns=fullflexible,
  keepspaces=true, backgroundcolor=\color{codebg}, frame=tb, framerule=0.4pt, rulecolor=\color{black!30},
  framesep=0pt, xleftmargin=26pt, framexleftmargin=20pt, xrightmargin=14pt, framexrightmargin=8pt,
  framextopmargin=6pt, framexbottommargin=6pt, numbers=left,
  numberstyle=\tiny\color{codeln}, numbersep=6pt, keywordstyle=\color{codekw}\bfseries,
  commentstyle=\color{codecm}, stringstyle=\color{codestr}, morestring=[s]{"""}{"""},
  emph={torch, nn}, emphstyle=\color{codefn}, emph={[2]self}, emphstyle={[2]\color{black!55}},
  emph={[3]GRAFF, TokenLift, ResBlock, ChannelNorm, voxel_shuffle, conv_block}, emphstyle={[3]\color{codestr}\bfseries},
  morekeywords={None, True}, showstringspaces=false, upquote=true, breaklines=true, aboveskip=6pt, belowskip=2pt}
\definecolor{best}{HTML}{D7EFD9}
\definecolor{strip}{HTML}{EDEDED}
\definecolor{tie}{HTML}{F8DCD9}
\definecolor{scratchrow}{HTML}{E3EBF6}   
\newcommand{\ci}[3]{\begin{tabular}[t]{@{}c@{}}#1\\[-2.5pt]{\tiny[#2,\,#3]}\end{tabular}}
\newcommand{\citie}[3]{\cellcolor{tie}\begin{tabular}[t]{@{}c@{}}#1\\[-2.5pt]{\tiny[#2,\,#3]}\end{tabular}}
\newcommand{\cibest}[3]{\cellcolor{best}\begin{tabular}[t]{@{}c@{}}\textbf{#1}\\[-2.5pt]{\tiny[#2,\,#3]}\end{tabular}}
\newcommand{\seen}{\rlap{\,$^\dagger$}}

\usepackage[colorlinks=true,linkcolor=black!70!blue,citecolor=black!70!blue,urlcolor=black!70!blue]{hyperref}

\newcommand{\figureref}[1]{Figure~\ref{#1}}
\newcommand{\tableref}[1]{Table~\ref{#1}}
\newcommand{\sectionref}[1]{Section~\ref{#1}}
\newcommand{\appendixref}[1]{Appendix~\ref{#1}}
\makeatletter
\newcommand{\floatconts}[3]{\centering\def\@fltype{table}\ifx\@captype\@fltype
  #2\label{#1}\par\smallskip #3\else #3\par\smallskip #2\label{#1}\fi}
\makeatother
\newenvironment{keywords}{\par\smallskip\noindent\small\textbf{Keywords.}~}{\par}

\title{\textbf{It's the Decoder, Not the Representation: Frozen Generalist Transformers for 3D Medical Segmentation}}
\author{Jayaraman J. Thiagarajan \qquad Rushil Anirudh \qquad Mahima Chaudhary\\[4pt]
  Amazon AGI\\
  \texttt{\{jayjt, rushila, mahchy\}@amazon.com}}
\date{}

\begin{document}

\maketitle

\begin{abstract}
In natural images, vision foundation models (FMs) have converged on three observations. A single frozen backbone
serves many tasks with light heads, vision transformers (ViTs) perform on par with convolutional networks (CNNs), and a
generalist matches domain specialists. 3D medical FMs follow this recipe, but in segmentation the observations have not
held. ViT FMs trail CNN FMs, frozen FMs trail nnU-Net trained from scratch, and generalists often trail modality
specialists. We show that the decoder rather than the representation is largely responsible. We introduce \mdc
(Grid-Resolved Aggregation of Frozen Features), a decoder for frozen plain ViTs that fuses all tapped depths on one
token grid, aggregates context before restoring resolution and reads the shallow depths through per-token linear lifts.
It handles tokens of any size and shape and is matched in size to standard decoders. With \mdc, all three observations
hold. On the CNN and the ViT of nnFoundation, which share their corpus and objective, \mdc reverses the ranking on ten
MRI tasks, so that the frozen ViT exceeds the frozen CNN in mean Dice, and closes 47\% to 71\% of the gap to nnU-Net
that existing decoders leave. To test whether a stronger representation closes the remaining 3.2 points, we read
\voxforge, a recent generalist ViT, with the same decoder, and it comes within 0.4 points of nnU-Net. Read by \mdc, both
frozen generalists outperform modality-specialist FMs on MRI and on CT.
\end{abstract}


\section{Introduction}

Vision foundation models (FMs) for natural images have converged on three observations.
\begin{enumerate}[label=(\alph*),leftmargin=*,itemsep=1pt,topsep=2pt]
\item A single frozen backbone serves many tasks, each with only a light head~\citep{oquab2024dinov2,simeoni2025dinov3}.
One forward pass of the encoder then serves all heads, whereas fine-tuning needs a copy of the encoder and a full
training run per task, so the cost of pretraining is paid once and shared by every task.
\item Vision transformers (ViTs), which scale with data, perform on par with convolutional (CNN) backbones, so that
dense and global tasks share one architecture~\citep{dosovitskiy2021vit,oquab2024dinov2}. Transformers are the backbone
of choice for global tasks such as classification and retrieval, and if dense tasks still required a CNN, every
pretraining effort would have to train and maintain two backbones.
\item A generalist trained on broad data matches or exceeds domain specialists~\citep{simeoni2025dinov3}. In medical
imaging, annotated and even unannotated data are scarce for most modalities and anatomies, so one model that learns
from all of them can serve modalities with little data, and it replaces a separate FM for each modality.
\end{enumerate}
Most recent 3D medical FMs follow this recipe. They are generalist ViTs, pretrained with masked modeling or
self-distillation on large collections that span CT, MRI and PET~\citep{nnfoundation2026,spectre,voxelfm,voxforge}. Their
observations, however, have not transferred to medical imaging, and least of all to segmentation, which makes up a
large part of clinical imaging workloads.

In 3D segmentation the evidence so far runs against all three. Under matched protocols, ViT FMs trail CNN FMs.
nnFoundation, the largest study to date with 2.1 million CT, MRI and PET volumes, pretrains a CNN and a ViT on the same
data with the same objective and releases the CNN for segmentation and the transformer for global
tasks~\citep{nnfoundation2026}. This gap concerns pretrained FMs rather than the transformer architecture itself, since
Primus, the plain ViT of nnFoundation, performs on par with CNNs when it is trained as a standalone segmentation
model~\citep{wald2025primus}. The two FMs, the CNN \nnfcnn and the ViT \nnfvit, differ only in architecture and capacity,
which allows a controlled comparison. Frozen, they show the same ranking. With \nnfcnn read by a 3D \unet and \nnfvit by
\unetr, the CNN outperforms the ViT on all ten tasks of an MRI suite covering anatomy and lesions
(\figureref{fig:diag}b). The frozen protocol also leaves a gap to full training. Even fine-tuned models rarely exceed
nnU-Net trained from scratch for each task~\citep{isensee2024revisited,nnfoundation2026}, and on our MRI suite both
frozen nnFoundation models with their standard decoders remain well below it. With existing decoders, the frozen
generalist \nnfvit also trails modality specialists, \triad on MRI and \spectre and \voxelfm on CT. Taken at face value, these results suggest that CNNs innately
carry more segmentation-relevant information, that a frozen backbone cannot replace full training and that a generalist
pays for its breadth.

We argue instead that these gaps lie largely in the decoder rather than in the representation. Our initial study with a
pointwise probe of the same frozen features, with no spatial operation, finds \nnfvit better on average
(\figureref{fig:diag}a). \nnfvit trails only on the four tasks whose small structures and lesion sub-regions require finer
features, and it leads \nnfcnn by 6.6 to 29.4 points on the other six, yet with \unetr it trails the \unet on all of them. The frozen
ViT thus holds more segmentation-relevant information than \unetr is able to leverage. The probe also suggests the remedy, as it fuses all tapped depths on the token grid,
which none of the standard ViT decoders does. For example, Primus, the ViT of nnFoundation, decodes only its last block with its PatchDecode~\citep{wald2025primus}, and
\dpt~\citep{ranftl2021dpt} and \unetr~\citep{hatamizadeh2022unetr} assign each tapped depth to a fixed scale, which
suits a hierarchical backbone but not a plain ViT whose taps share one stride. The 3D
\unet~\citep{ronneberger2015unet,cicek2016unet3d} of a CNN instead receives features at full resolution from its native
pyramid. We therefore propose \mdc (Grid-Resolved Aggregation of Frozen Features), a decoder for frozen plain ViTs that
fuses all tapped depths on one common token grid, aggregates context before restoring resolution and reads the shallow
depths through per-token linear lifts. We evaluate \mdc in three steps. The nnFoundation pair shares its corpus and
objective and thus isolates the architecture. Since a frozen \nnfvit read by \mdc still trails full training, we then
ask whether a stronger representation closes the gap, with \voxforge~\citep{voxforge}, a recent generalist ViT
pretrained with self-distillation on MRI and CT that reports state-of-the-art frozen results. Finally, we compare both
generalists with modality-specialist FMs on MRI and CT.

With \mdc, each observation holds on our benchmarks. A frozen backbone comes close to full training, as \mdc closes
47\% to 71\% of the gap of \nnfvit to nnU-Net trained from scratch for each task that existing decoders leave. The 3.2
points that remain are thus at most what the frozen representation of \nnfvit lacks, and the stronger generalist
\voxforge, read by the same decoder, reaches 82.5 mean Dice against 82.9 for nnU-Net, which reduces the gap to 0.4
points. The frozen ViT also performs on par with the frozen CNN, since on the ten MRI tasks \nnfvit exceeds or
matches \nnfcnn with its \unet on seven in mean Dice. Finally, read by \mdc, both frozen generalists outperform the MRI
specialist \triad on MRI and the CT specialists \spectre and \voxelfm on four CT tasks, and \voxforge is the strongest of
them, although the FMs also differ in architecture, token size and capacity. Frozen generalist transformers thus deliver in segmentation once the decoder is built for them.

\noindent \textbf{Contributions.} (i) Evidence on a controlled FM pair that a frozen ViT carries more
segmentation-relevant information than its CNN counterpart and than standard decoders use, against the view that CNNs
are innately better suited to segmentation. (ii) \mdc, a decoder for frozen plain-ViT FMs that handles tokens of any size
and shape. (iii) An MRI benchmark of existing decoder designs against the frozen CNN and nnU-Net trained from scratch,
which shows that a frozen generalist read by \mdc comes close to full training, within 0.4 points with \voxforge. (iv) A
comparison on MRI and CT showing that frozen generalist FMs read by \mdc outperform modality-specialist
FMs~\citep{triad,spectre,voxelfm}.
(v) An analysis that builds \mdc one component at a time and shows which errors it reduces.

\section{Related work}

\noindent \textbf{Foundation models and their evaluation.}
3D medical FMs are pretrained with contrastive, masked-modeling, self-distillation or inpainting objectives on large CT
and MRI collections~\citep{tang2022swinunetr,nnfoundation2026,spectre,voxelfm,triad,voxforge}. Most are trained on one
modality, such as \spectre and \voxelfm on CT and \triad on MRI, whereas nnFoundation and \voxforge train one generalist
on several modalities, and \voxforge pretrains a plain ViT with self-distillation on MRI and CT for dense 3D features. They are mostly evaluated by fine-tuning in
nnU-Net~\citep{isensee2021nnunet}, where few beat nnU-Net trained from scratch~\citep{isensee2024revisited,nnfoundation2026},
and such scores entangle representation quality with adaptation choices~\citep{reform3d}. In natural images, frozen features are assessed with linear probes and light
heads~\citep{he2022mae,oquab2024dinov2,simeoni2025dinov3}, and the best dense features often lie in intermediate
layers~\citep{bolya2025perception}.

\noindent \textbf{Decoders for plain and frozen ViTs.}
Segmentation heads for a plain ViT~\citep{dosovitskiy2021vit} must recover resolution from tokens that all share one
stride. SETR upsamples the final map~\citep{zheng2021setr}, ViTDet derives a pyramid from it~\citep{li2022vitdet}, \dpt
reassembles a pyramid from several depths~\citep{ranftl2021dpt} and ViT-Adapter adds convolutional priors to the
backbone~\citep{chen2023vitadapter}. Multi-level heads such as UperNet and SegFormer were built for hierarchical
encoders~\citep{xiao2018upernet,xie2021segformer}. On a plain ViT, whose taps share one stride, a SegFormer-style all-MLP head
reduces to a per-token fusion of the depths followed by fixed upsampling, with no spatial operation. Our pointwise
probe (\sectionref{sec:diag}) has this form and serves only as a diagnostic of what the frozen tokens hold.
\mdc keeps its fusion of all depths on one token grid but is a trained decoder, which decodes the fused map with a
convolutional context trunk, learned overlapping upsampling stages and token lifts of the shallow depths. In 3D, \unetr and Swin UNETR map depths to
fixed decoder stages and add an image branch~\citep{hatamizadeh2022unetr,hatamizadeh2021swinunetr}, and Primus decodes only the final map~\citep{wald2025primus}.
For frozen 2D ViTs, task-agnostic upsamplers raise the resolution of one
layer~\citep{suri2024lift,fu2024featup,huang2025loftup,couairon2025jafar,wimmer2025anyup}, whereas \mdc is a
task-trained 3D head that fuses all tapped depths of a frozen ViT.

\section{Is the gap in the representation or in the decoder?}
\label{sec:diag}

Throughout this paper, the encoder is frozen and only the head is trained (\sectionref{sec:setup}), and nnU-Net trained
from scratch serves on MRI as an upper reference for what full training reaches. For a plain ViT we tap $K$ blocks spread over its depth, and for a CNN the head receives all encoder stages.

\paragraph{A controlled pair.}
nnFoundation~\citep{nnfoundation2026} pretrains a convolutional and a transformer FM on the same 2.1 million CT, MRI and
PET volumes from 125 sources, both with masked autoencoding on $192^3$ crops. \nnfcnn is the ResEnc-L encoder of
nnU-Net~\citep{isensee2024revisited}, with six stages from full to 1/32 resolution, and \nnfvit is a Primus
ViT~\citep{wald2025primus} with 40 blocks and $8^3$-voxel tokens. The two differ only in architecture and capacity (102M
against 674M parameters).

\noindent \textbf{The frozen transformer makes more information linearly accessible.}
To compare what the two frozen encoders hold, we introduce a pointwise probe on each task with the encoder frozen. It
normalizes every tapped depth with a LayerNorm, maps the features to class logits with a $1\times 1\times1$ convolution
at the encoder's own resolution, and upsamples the logits trilinearly. For the ViT it concatenates the tapped depths on
the token grid, and for the CNN it reads every stage at its native resolution and sums the stage logits, so the CNN keeps
its full-resolution stages. The probe has no spatial operation and no hidden layer, so its accuracy measures the
information that the frozen features make linearly accessible at each position. Surprisingly, over ten MRI tasks \nnfvit reaches 62.9 mean Dice against 53.3 for \nnfcnn (\figureref{fig:diag}a), and it
trails only on tasks where small structures and lesion sub-regions depend on finer detail. The probe is a diagnostic, and our main
claim rests on trained decoders.

\begin{figure}[t]
\floatconts{fig:diag}
{\caption{The frozen ViT holds more segmentation-relevant information, but its standard decoder does not use it. Each bar is
the Dice of the frozen \nnfvit minus that of the frozen \nnfcnn on one of the ten MRI tasks, orange where \nnfvit is ahead
and gray where \nnfcnn is ahead. (a) The same pointwise probe on both encoders, each read at its own
resolution (\sectionref{sec:diag}). (b) Each encoder
with its standard decoder, the 3D \unet on \nnfcnn and \unetr on \nnfvit. \nnfcnn now leads on
all ten tasks, by 1.3 points on average.}}
{\includegraphics[width=\linewidth]{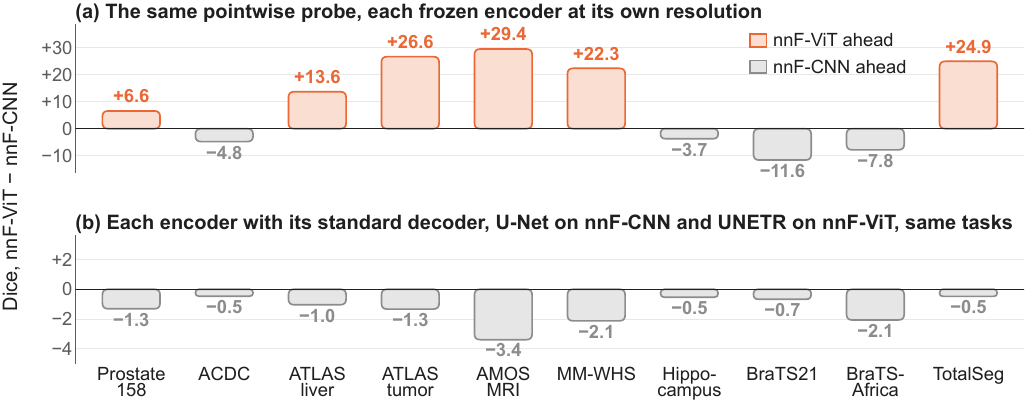}}
\end{figure}

\noindent \textbf{The standard decoders reverse the ranking.}
With the 3D \unet for \nnfcnn and \unetr for \nnfvit, \nnfcnn outperforms \nnfvit on all ten MRI tasks
(\figureref{fig:diag}b), by 1.3 points on average and significantly on eight. A 3D \dpt of matched size on \nnfvit also trails the \unet by 1.8 points on average, and \nnfvit's own Primus decoder, which reads only its last block,
trails furthest (\tableref{tab:mri}).
These decoders rest on assumptions that a frozen ViT does not meet. PatchDecode reads only the last block, and \unetr and
\dpt assign each tapped depth to a fixed scale although the taps of a plain ViT share one stride. The pointwise probe
instead fuses all depths on the token grid, which points to the decoder we develop next.


\section{Grid-Resolved Aggregation of Frozen Features}
\label{sec:lift}

The \mdc decoder is designed to derive the segmentation primarily from the frozen tokens and to leverage the raw image only as a gated complement
(\figureref{fig:arch}). Each of its components addresses the shortcomings listed in \sectionref{sec:diag}. All depths
are fused on a common token grid rather than assigned to fixed stages, context is aggregated before resolution
is restored, and the finest stages read the shallow depths through token lifts rather than the image. Listing~\ref{lst:lift} in \appendixref{app:code} gives the complete implementation in PyTorch.

\noindent \textbf{Notation.}
Let $x$ denote the input volume and $t_l \in \mathbb{R}^{d \times n_1 \times n_2 \times n_3}$, for $l = 0,\dots,K-1$, the
outputs of the $K$ tapped blocks of the frozen encoder, ordered from shallow to deep, where $d$ is the embedding width and
$n_i$ is the input size divided by the token size $p_i$ along axis $i$. We first describe \mdc for isotropic tokens of side
$p = 2^S$, with $S$ upsampling stages, and then other token shapes. $\mathrm{conv}_k$ denotes a convolution with kernel
size $k$.

\begin{figure}[t]
\floatconts{fig:arch}
{\caption{\mdc decoder for \nnfvit, which taps blocks 0, 10, 20, 29 and 39. Gray boxes are frozen and red boxes trained.
\badge{1} Common token grid. All tapped depths are layer-normalized, concatenated and fused at token resolution. \badge{2} Context trunk. Three residual blocks refine this map on the token grid before
any upsampling. \badge{3} Token lifts. A per-token linear map followed by a voxel shuffle turns the shallow taps
into the skip features at 1/4, 1/2 and full resolution.
\badge{4} Gated raw image. The image branch enters at full resolution through a zero-initialized gate.}}
{\includegraphics[width=\linewidth]{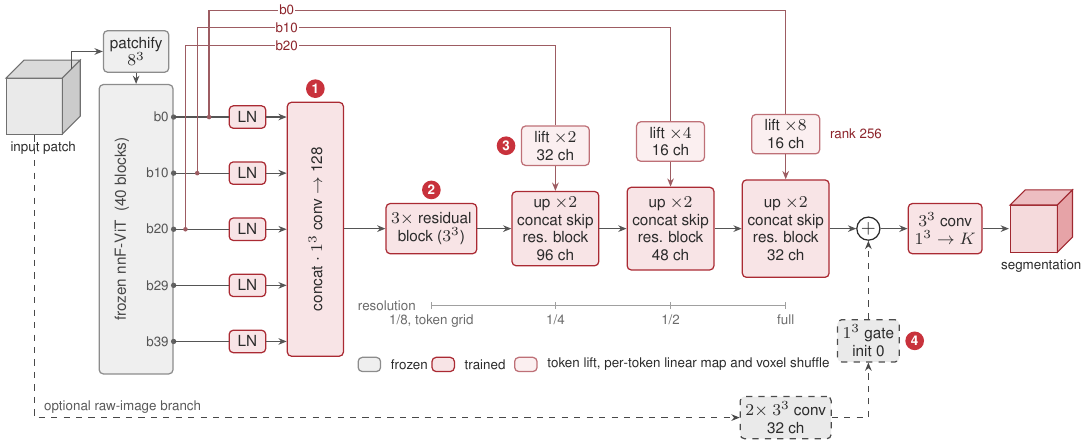}}
\end{figure}

\noindent \textbf{Integration of all depths.}
The most critical design decision is to fuse all tapped depths on a common token grid,
\begin{equation}
z = \mathrm{conv}_1\big(\big[\,\mathrm{LN}_0(t_0);\ \dots;\ \mathrm{LN}_{K-1}(t_{K-1})\,\big]\big) \in \mathbb{R}^{c_0 \times n_1 \times n_2 \times n_3},
\end{equation}
where $[\,\cdot\,;\,\cdot\,]$ denotes concatenation along the channel dimension. Every depth thus contributes to every
later stage, and the decoder learns how to weight the depths instead of inheriting a fixed assignment. Since the activation scale of a
ViT grows with depth, each tap is layer-normalized before the concatenation, an implementation detail that keeps any one
depth from dominating the fusion. Adding the same per-tap normalization to \unetr did
not improve its results (79.8 against 79.6 on MRI and 77.1 against 77.4 on CT, the ladder tasks of \figureref{fig:how}a). Each tap there has its own path, and the decoder blocks that merge the
paths apply instance normalization, so no layer sees the raw taps of all depths together.

\noindent \textbf{Context before resolution.}
A trunk of residual blocks, each of two $\mathrm{conv}_3$ layers with instance normalization, refines $z$ on the token
grid, so that neighboring tokens are combined before any upsampling, on a grid with $p^3$ times fewer positions than the
input. $S$ upsampling stages then restore full resolution. Each stage applies an overlapping transposed convolution
(kernel $4\times4\times4$, stride 2) with layer normalization and a GELU, concatenates a skip feature at the new resolution and
combines both with a residual block of two $\mathrm{conv}_3$ layers. The overlap lets adjacent tokens jointly determine the
voxels near their common boundary.

\noindent \textbf{Token lifts.}
The skip feature of stage $s = 1,\dots,S$, at stride $p/2^s$, is obtained from a shallow tap, so that the shallowest
depths, which retain the most local detail, feed the finest stages. A token lift with upsampling factor $r$ and $c$
output channels is
\begin{equation}
L_r(t) = \mathrm{IN}\big(\mathcal{S}_r(W t)\big), \qquad W \in \mathbb{R}^{c r^3 \times d},
\end{equation}
where $W$ acts on each token independently and $\mathcal{S}_r$ is the voxel shuffle~\citep{shi2016pixelshuffle}, which
rearranges the $c r^3$ channels of each token into a block of $r^3$ voxels with $c$ channels. Stage $s$ uses $r = 2^s$.
Each voxel of the lifted map is a linear function of the single token that covers it, so the lift mixes no information
between tokens, and any sub-token pattern it produces must be decodable from that token. Lifts with many output channels
are factorized through a low-rank bottleneck. The output stage applies a $\mathrm{conv}_3$ layer with instance
normalization and a $\mathrm{conv}_1$ layer that produces the class logits.

\noindent \textbf{Gated raw-image input.}
Like \unetr, \mdc also receives the raw image, here through a gate. The full-resolution features $h$ of the last
upsampling stage become $h' = h + G(\phi(x))$, where $\phi$ is the two-layer image branch of \unetr and $G$ a
$\mathrm{conv}_1$ layer initialized to zero, as in~\citet{zhang2023controlnet}, so training engages the image only as far
as it helps. Without the branch, \mdc decodes the frozen tokens alone. We report this setting, \mdc (tokens only), as an ablation that measures how much the decoder reads from the tokens.

\noindent \textbf{Any token geometry.}
For tokens of $p_1 \times p_2 \times p_3$ voxels, \mdc has $\max_i \log_2 p_i$ stages, each of which doubles an axis only
while it is below full resolution, and the token lifts use per-axis factors. For a token side that is not a power of two,
one fixed trilinear resize follows the last stage. Every skip feature thus remains a linear function of its own token for
every geometry. For anisotropic tokens, stage $s$ applies a transposed convolution of kernel 4 and stride 2 along the doubled axes and of
kernel 3 and stride 1 along the others, and a token lift with factors $r = (r_1, r_2, r_3)$ rearranges the
$c\, r_1 r_2 r_3$ channels of each token into a block of $r_1 \times r_2 \times r_3$ voxels. For such tokens, a second
gated image branch enters one stage before full resolution, on the input average-pooled to that stage, since large
in-plane tokens would otherwise leave a fourfold in-plane upsampling to the last stage alone. For a token side $p$ that is
not a power of two, \mdc runs $S = \lfloor \log_2 p \rfloor$ stages with lifts of $r = 2^s$ and then one fixed trilinear
resize by $p/2^S$, its only operation without learned weights.

\noindent \textbf{Configuration.}
On \nnfvit, \mdc uses $c_0 = 128$, a trunk of three residual blocks, stages of 96, 48 and 32 channels and token lifts
with $(r, c) = (2, 32)$, $(4, 16)$ and $(8, 16)$, with 9.11M trainable parameters, and 9.08M with tokens
only, against 9.50M and 9.45M for \unetr. On \spectre, it has four stages of 128, 96, 64 and 48 channels and lifts of 48,
32, 16 and 16 channels, with 14.27M against 14.25M parameters, and 14.20M against 14.20M with tokens only.
On \voxelfm, it uses $c_0 = 192$ and stages of 128, 96 and 48 channels, with 14.68M against 14.71M parameters with the raw
image and 14.65M against 14.65M with tokens only. On \voxforge, whose tokens and taps match those of \nnfvit, it uses the
configuration of \nnfvit, with 9.32M against 9.57M parameters, and 9.29M against 9.52M with tokens only.

\section{Experimental protocol}
\label{sec:setup}

All experiments share one protocol, in which the encoder is frozen and only the head is trained.

\noindent \textbf{Encoders.}
Each encoder receives its input under the intensity normalization of its own pretraining (\tableref{tab:encoders}). The
nnFoundation pair~\citep{nnfoundation2026} shares its pretraining corpus, objective and framework and differs only in
architecture and capacity, which makes it the controlled pair of \sectionref{sec:diag}. \spectre~\citep{spectre} and
\voxelfm~\citep{voxelfm} are CT transformers trained with self-distillation on other corpora. We use the self-supervised
\spectre checkpoint without its vision-language stage and the released \voxelfm teacher. The MRI specialists are the
PlainConv CNN and the Swin-B of \triad~\citep{triad}, pretrained with SimMIM on about 131 thousand MRI volumes
(Triad-131K) and read by the 3D \unet with the percentile normalization of their pretraining. Both are hierarchical, so
\mdc does not apply to them. The recent \voxforge~\citep{voxforge} is a
generalist ViT pretrained with self-distillation on MRI and CT (\sectionref{sec:voxforge}). The tokens of \spectre are
anisotropic and the token side of \voxelfm is not a power of two, so the four ViTs cover the token geometries for which
\mdc is defined (\sectionref{sec:lift}). For each ViT we tap $K = 5$ blocks spread over its depth, blocks 0, 10, 20, 29 and 39 of \nnfvit, 0, 6, 12,
17 and 23 of \voxforge, 4, 9, 14, 19 and 23 of \spectre and 2, 4, 6, 9 and 11 of \voxelfm. The pretraining
corpus of \spectre contains images of AMOS22 and TotalSegmentator, and that of \voxelfm images of TotalSegmentator. This
does not affect the comparison of decoders on the same encoder, which read the same frozen tokens, but it may favor these
encoders in comparisons between encoders. The nnFoundation corpus of 125 sources may also contain images of our
evaluation sets, but \nnfcnn and \nnfvit share it, so it does not affect their comparison.

\begin{table}[t]
\floatconts{tab:encoders}
{\caption{Frozen encoders. Architecture, encoder parameters, token size in voxels, pretraining objective and data, and
the intensity normalization each encoder receives, which is that of its own pretraining.}}
{\footnotesize\setlength{\tabcolsep}{3pt}
\resizebox{\linewidth}{!}{%
\begin{tabular}{@{}l l c c l l@{}}
\toprule
encoder & architecture & params & token & pretraining & input normalization \\
\midrule
\nnfcnn & ResEnc-L encoder, 6 stages & 102M & -- & MAE, 2.1M CT, MRI, PET & z-score \\
\nnfvit & Primus ViT, 40 blocks, width 1056 & 674M & $8^3$ & MAE, 2.1M CT, MRI, PET & z-score \\
\voxforge & Primus ViT, 24 blocks, width 1152 & 388M & $8^3$ & self-distillation, $\sim$235K MRI, CT & percentiles to $[0, 1]$ \\
\spectre & ViT, 24 blocks, width 1080 & 339M & $8\times16\times16$ & self-distillation, $\sim$230K CT & $[-1000, 1000]$\,HU to $[0, 1]$ \\
\voxelfm & ViT, 12 blocks, width 864 & 110M & $14^3$ & self-distillation, $\sim$137K CT & $[-1000, 1900]$\,HU, z-score \\
\bottomrule
\end{tabular}}
}
\end{table}

\noindent \textbf{Evaluation sets.}
\tableref{tab:datasets} lists the ten MRI and four CT tasks. The MRI sets use the cross-validation folds of the nnU-Net
framework, and the reported Dice is the mean over the evaluated folds, each scored on its own validation cases. Results
are averaged over five folds, except the two BraTS and TotalSegmentator MRI datasets, which use three. On
CT every head is trained on one split, but the \nnfcnn \unet and the \nnfvit heads are trained three times with
different seeds, the reported Dice is the mean over the three runs, and the per-case Dice is averaged over the runs
before any test or interval. TotalSegmentator CT follows the
protocol of Merlin~\citep{blankemeier2024merlin}, with 20 structures on 401 body CT scans. It is scored on the official
test split of 34 cases, with all or 10\% of the training cases, and the 10\% subset is a fixed random sample used for
every head.

\begin{table}[t]
\floatconts{tab:datasets}
{\caption{Evaluation sets, with the number of classes scored on each.}}
{\scriptsize\setlength{\tabcolsep}{3pt}\centering
\begin{tabular}{@{}l l l c@{}}
\toprule
dataset & modality & target & classes \\
\midrule
Prostate158~\citep{adams2022prostate158} & MRI (T2w) & prostate zones & 2 \\
ACDC~\citep{bernard2018acdc} & cine MRI & cardiac structures & 3 \\
ATLAS liver, tumor~\citep{quinton2023atlas} & contrast MRI & liver, liver tumor & 1, 1 \\
AMOS MRI~\citep{ji2022amos} & MRI & abdominal organs & 13 \\
MM-WHS MRI~\citep{zhuang2019mmwhs} & MRI & whole heart & 7 \\
MSD Hippocampus~\citep{antonelli2022msd} & MRI & hippocampus & 2 \\
BraTS 2021~\citep{baid2021brats} & MRI, 4 sequences & glioma sub-regions & 3 \\
BraTS-Africa~\citep{adewole2023bratsafrica} & MRI, 4 sequences & glioma sub-regions & 3 \\
TotalSegmentator MRI~\citep{dantonoli2025totalsegmri} & MRI & body structures & 48 \\
\midrule
AMOS22~\citep{ji2022amos} & CT & abdominal organs & 15 \\
TotalSegmentator~\citep{wasserthal2023totalseg} & CT & body structures & 20 \\
ImageCAS~\citep{zeng2023imagecas} & CT angiography & coronary arteries & 1 \\
\bottomrule
\end{tabular}}
\end{table}

\noindent \textbf{Decoders.}
On the frozen ViTs we compare four heads, and two references bracket them.
\begin{enumerate}[label=(\roman*),leftmargin=*,itemsep=1pt,topsep=2pt]
\item PatchDecode is the Primus \nnfvit's own decoder~\citep{wald2025primus}. It reads only the last block and
restores resolution with transposed convolutions, so it receives tokens only by design.
\item \unetr~\citep{hatamizadeh2022unetr} maps the deepest tap to its coarsest decoder stage and each shallower tap,
upsampled by a chain of transposed convolutions, to a successively finer stage, and a convolutional branch on the raw
image supplies the full-resolution stage.
\item \dpt~\citep{ranftl2021dpt} also assigns each tapped depth to a fixed scale but fuses the scales progressively from
coarse to fine. Our 3D \dpt reads the four deepest of the five taps. Each is projected by a $1\times1\times1$ convolution
and resampled to strides 2, 4, 8 and 16 by a transposed convolution with kernel 4 and stride 4, a transposed convolution
with kernel 2 and stride 2, the identity and a strided $3\times3\times3$ convolution, and then mapped to 96 channels by a
$3\times3\times3$ convolution. The fusion proceeds from the coarsest level with two residual convolution units per level,
trilinear upsampling to the next finer level and a $1\times1\times1$ convolution. The head applies a $3\times3\times3$
convolution, upsamples to full resolution and ends with a $3\times3\times3$ convolution to 32 channels, a ReLU and a
$1\times1\times1$ convolution to the classes. The image branch of \unetr is concatenated at full
resolution before the last $3\times3\times3$ convolution. \dpt was run with \nnfvit on the ten MRI tasks.
\item \mdc is our decoder (\sectionref{sec:lift}). On \nnfvit it has 9.11M trainable parameters, and
9.08M with tokens only, against 9.50M and 9.45M for \unetr and 8.98M and 8.92M for \dpt. On every encoder it is matched
to \unetr in size (\sectionref{sec:lift}), with its cost in \appendixref{app:compute}.
\item The frozen \nnfcnn is read by the 3D \unet~\citep{cicek2016unet3d} of nnU-Net ResEnc-L, which receives all six
encoder stages through its skip connections. This is the first reference.
\item nnU-Net with the ResEnc-L encoder~\citep{isensee2024revisited} is trained from scratch with the default nnU-Net
trainer for 1000 epochs, so that all of its weights adapt to each task. This is the second reference.
\end{enumerate}
All decoders on the ViTs except PatchDecode receive the raw image through the same image branch. To measure how much
each decoder reads from the frozen tokens themselves, we also evaluate \unetr, \dpt and \mdc without it, for example
\mdc \noimg and \unetr \noimg.

\noindent \textbf{Training.}
All heads are trained in the nnU-Net framework~\citep{isensee2021nnunet} with the same loss
(Dice plus cross-entropy), augmentation and sliding-window inference, so that the decoder is the only variable. They use
AdamW with a learning rate of $10^{-3}$, a warm-up over the first 3{,}750 iterations and 75{,}000 iterations in total, at
the planned patch size of each dataset. The two TotalSegmentator CT tasks use a learning rate of $3\cdot10^{-3}$ and
62{,}500 iterations on eight GPUs. For the four MRI sequences of BraTS, the transformer body stays frozen while the patch
embedding is extended to the input channels and trained with the head. On every other task the whole encoder is frozen.
The nnU-Net defaults, SGD with deep supervision, were tuned for networks trained end to end from scratch rather than for
heads on frozen encoders, and deep supervision is disabled for every head alike. Under this recipe the \nnfcnn \unet
remains ahead of \mdc on ATLAS tumor, Hippocampus and BraTS-Africa and ties it on BraTS21
(\tableref{tab:mri}), so the recipe does not prevent it from leading where its full-resolution stages matter.

\noindent \textbf{Scoring and statistics.}
Dice is averaged over the classes present in each case, and classes absent from every reference case of a fold are
excluded from that fold's mean. TotalSegmentator MRI is scored on the 50 structures annotated in its public release
(v3.0), in which the vertebrae and the intervertebral discs form one class each. Of these we exclude the two adrenal
glands, which the \nnfcnn \unet and \unetr never predict, so 48 classes remain. Scored over all 50
classes, with these glands at zero Dice, the ranking is unchanged, with 60.4 for \mdc against 47.6 for the \nnfcnn \unet
and 47.1 for \unetr. Two heads are compared with a two-sided Wilcoxon signed-rank test on the paired per-case Dice,
Holm-corrected within each family of tests, one family per comparison (for example \mdc against \unetr with the raw
image) pooled over all encoders and tasks. A difference is significant at an adjusted $p < 0.05$. As the effect size we
report the median per-case difference with a 95\% bootstrap interval over cases (5000 resamples). The test and the
interval can disagree on small effects, since the test uses the ranks of all differences and the interval only their
median. We also report the normalized surface Dice (NSD) at a tolerance of 2\,mm~\citep{nikolov2021nsd}, the fraction of
the predicted and reference surfaces that lies within 2\,mm of the other, averaged over classes per case and then over
cases, and the 95th-percentile Hausdorff distance (\appendixref{app:surface}).

\section{How far can a frozen generalist ViT be pushed on MRI?}
\label{sec:results}

\begin{figure*}[t]
\floatconts{fig:findings}
{\caption{MRI. Left, mean Dice over the ten MRI tasks for the frozen \nnfvit read by its own Primus decoder (PatchDecode,
tokens only), \dpt, \unetr and \mdc, and the frozen \nnfcnn with its \unet. Right, \mdc on \nnfvit minus the \unet on \nnfcnn per task,
colored as in \figureref{fig:diag}. Per-task values with intervals are in \tableref{tab:mri} and paired tests in
\appendixref{app:paired}.}}
{\includegraphics[width=\linewidth]{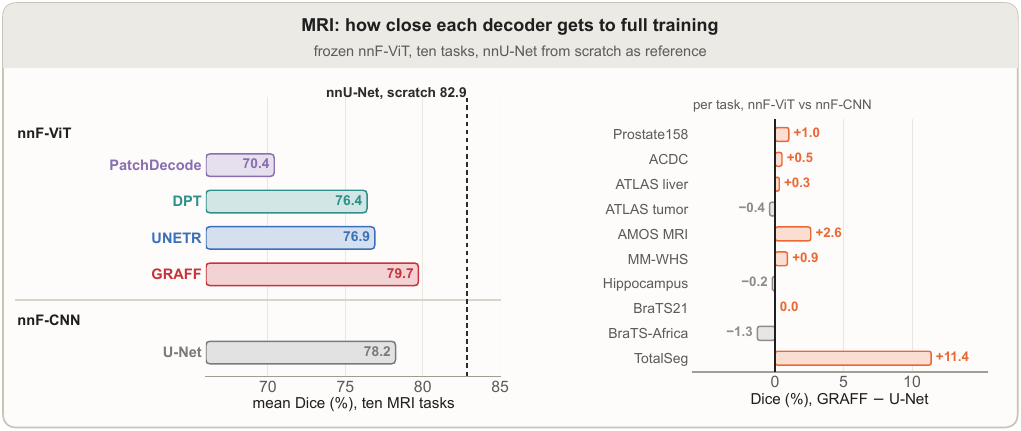}}
\end{figure*}

\noindent \textbf{Setup.}
We read the frozen \nnfvit of the controlled pair (\sectionref{sec:diag}) with PatchDecode, \dpt, \unetr and \mdc and
compare them with the frozen \nnfcnn read by its 3D \unet and with nnU-Net trained from scratch
(\sectionref{sec:setup}). The ten MRI tasks cover prostate, cardiac, liver, abdominal, hippocampal, brain tumor and
whole-body structures (\tableref{tab:datasets}).

\noindent \textbf{The decoder decides how close a frozen FM comes to full training.}
Over the ten MRI tasks, the frozen \nnfvit reaches 70.4 mean Dice with its own Primus decoder, 76.4 with \dpt, 76.9 with
\unetr and 79.7 with \mdc (\figureref{fig:findings}, \tableref{tab:mri}). Only \mdc exceeds the frozen \nnfcnn, and \mdc has the highest Dice of the four \nnfvit decoders on every task. On TotalSegmentator MRI it leads \nnfcnn by 11.4 points and is
more accurate on 47 of its 48 structures and equal on the prostate (\figureref{fig:organs-mri}). nnU-Net trained from scratch, in which every weight
adapts to the task, reaches 82.9. The frozen \nnfvit trails it by 12.5, 6.5 and 6.0 points with PatchDecode, \dpt and
\unetr. In comparison, \mdc shrinks the gap to 3.2 points. It is significantly below
nnU-Net on seven of the ten tasks, and the largest gap remains on TotalSegmentator MRI, with 61.0 against 74.2. Whether a larger decoder on the frozen features would close part of this gap remains open, so the gap is at most what
the frozen representation lacks, and it marks the target for pretraining research (\sectionref{sec:voxforge}).

\begin{table*}[t]
\floatconts{tab:mri}
{\caption{Every decoder on the frozen \nnfvit on ten MRI tasks, with the frozen \nnfcnn with its \unet, nnU-Net ResEnc-L trained from scratch with all weights and the MRI specialists \triad CNN and Swin-B (SimMIM) with their \unet as references. PatchDecode is the own decoder of the Primus \nnfvit, which reads only the last block. Each cell gives the mean Dice score and its 95\% bootstrap interval over cases. Results are over five folds, except the two BraTS datasets and TotalSegmentator MRI, which use three. Per task, green and bold mark the best frozen head of the whole table, over both inputs and all encoders, and light red a frozen head that does not differ significantly from it (two-sided Wilcoxon signed-rank test on the paired per-case Dice, Holm-adjusted over the table, $p \geq 0.05$). nnU-Net trained from scratch, shaded in blue, trains all its weights on each task, so it is a reference outside the frozen pool and is not marked. ATLAS L and T are the liver and tumor labels of ATLAS, and TS is TotalSegmentator. Paired tests are in \tableref{tab:paired-mri}.}}
{\scriptsize\setlength{\tabcolsep}{1.5pt}\renewcommand{\arraystretch}{1.05}\centering
\resizebox{\linewidth}{!}{%
\begin{tabular}{@{}lcccccccccc@{\hspace{6pt}}c@{}}
\toprule
 & Prost. & ACDC & ATLAS L & ATLAS T & AMOS & MM-WHS & Hippo. & BraTS21 & BraTS-A & TS & Mean \\
\midrule
\rowcolor{strip}\multicolumn{12}{@{}l}{\textit{References}} \\
\addlinespace[2pt]
\rowcolor{scratchrow}nnU-Net, scratch & \ci{82.5}{81.4}{83.6} & \ci{91.4}{90.9}{91.9} & \ci{92.2}{90.7}{93.4} & \ci{62.3}{54.5}{70.0} & \ci{86.4}{85.2}{87.5} & \ci{87.5}{86.0}{89.0} & \ci{88.7}{88.3}{89.0} & \ci{84.7}{83.6}{85.7} & \ci{78.8}{75.2}{82.3} & \ci{74.2}{69.7}{78.4} & 82.9 \\
\addlinespace[3pt]
\nnfcnn (\unet) & \ci{78.2}{76.8}{79.6} & \citie{89.2}{88.3}{90.0} & \ci{90.5}{88.0}{92.4} & \citie{57.6}{49.8}{65.2} & \ci{79.2}{77.2}{81.1} & \ci{86.1}{83.7}{88.2} & \cibest{89.5}{89.1}{89.9} & \cibest{84.1}{83.0}{85.2} & \cibest{78.4}{74.6}{81.9} & \ci{49.6}{44.4}{54.9} & 78.2 \\
\addlinespace[3pt]
\triad CNN (\unet) & \ci{76.4}{75.1}{77.7} & \ci{88.1}{87.1}{89.1} & \ci{89.6}{87.4}{91.3} & \ci{50.7}{43.5}{58.1} & \citie{81.4}{79.8}{83.0} & \ci{86.3}{84.6}{88.1} & \ci{89.1}{88.7}{89.5} & \ci{83.6}{82.8}{84.9} & \ci{76.0}{72.0}{79.6} & \ci{52.7}{49.2}{56.2} & 77.4 \\
\addlinespace[3pt]
\triad Swin-B (\unet) & \ci{77.2}{75.9}{78.3} & \ci{86.8}{85.7}{87.8} & \ci{90.1}{88.2}{91.7} & \ci{52.2}{44.7}{59.1} & \citie{81.5}{80.0}{82.9} & \citie{86.6}{84.9}{88.4} & \ci{88.9}{88.5}{89.2} & \ci{83.0}{81.4}{83.8} & \ci{76.9}{72.9}{80.5} & \ci{57.8}{53.9}{61.3} & 78.1 \\
\midrule
\rowcolor{strip}\multicolumn{12}{@{}l}{\textit{\nnfvit, tokens only}} \\
\addlinespace[2pt]
PatchDecode & \ci{71.7}{70.2}{73.2} & \ci{82.2}{80.8}{83.4} & \ci{86.4}{84.0}{88.5} & \ci{45.7}{38.3}{53.2} & \ci{68.0}{65.2}{70.7} & \ci{78.6}{73.7}{82.6} & \ci{86.5}{86.1}{86.9} & \ci{80.2}{79.1}{81.3} & \ci{73.1}{69.3}{76.7} & \ci{31.7}{27.4}{35.9} & 70.4 \\
\addlinespace[3pt]
\unetr & \ci{76.9}{75.7}{78.1} & \ci{86.7}{85.8}{87.6} & \ci{89.3}{87.3}{91.1} & \ci{55.9}{49.1}{62.7} & \ci{75.4}{73.4}{77.4} & \ci{83.8}{80.9}{86.4} & \ci{87.1}{86.7}{87.4} & \ci{81.2}{80.2}{82.3} & \ci{74.9}{71.1}{78.5} & \ci{47.2}{42.1}{52.2} & 75.8 \\
\addlinespace[3pt]
\dpt & \ci{77.8}{76.4}{79.0} & \ci{86.1}{84.8}{87.1} & \ci{88.4}{84.1}{91.2} & \ci{50.1}{38.3}{61.1} & \ci{72.7}{70.5}{74.9} & \ci{84.0}{80.8}{86.9} & \ci{87.5}{87.2}{87.8} & \ci{82.0}{80.9}{83.1} & \ci{76.6}{72.7}{80.2} & \ci{45.8}{40.9}{50.3} & 75.1 \\
\addlinespace[3pt]
\mdc & \cibest{79.2}{77.8}{80.5} & \citie{89.2}{88.5}{89.8} & \cibest{91.0}{88.8}{92.7} & \cibest{58.8}{50.5}{66.9} & \ci{81.1}{79.5}{82.7} & \citie{86.6}{84.6}{88.5} & \ci{88.2}{87.8}{88.5} & \ci{83.0}{81.9}{84.0} & \citie{77.6}{74.0}{81.1} & \citie{58.8}{54.0}{63.5} & 79.3 \\
\midrule
\rowcolor{strip}\multicolumn{12}{@{}l}{\textit{\nnfvit, with image access}} \\
\addlinespace[2pt]
\unetr & \ci{76.9}{75.7}{78.1} & \ci{88.7}{87.8}{89.5} & \ci{89.5}{87.3}{91.3} & \ci{56.3}{49.3}{63.0} & \ci{75.8}{73.7}{77.8} & \ci{84.0}{81.4}{86.3} & \ci{89.0}{88.6}{89.3} & \ci{83.4}{82.3}{84.5} & \ci{76.3}{72.3}{80.1} & \ci{49.1}{44.0}{54.0} & 76.9 \\
\addlinespace[3pt]
\dpt & \ci{76.5}{75.0}{77.8} & \ci{88.0}{86.8}{89.1} & \ci{89.0}{86.8}{90.8} & \ci{53.1}{45.2}{61.1} & \ci{75.9}{73.7}{78.0} & \ci{85.0}{82.1}{87.5} & \ci{89.0}{88.6}{89.3} & \ci{83.8}{82.7}{84.8} & \ci{76.9}{73.0}{80.7} & \ci{46.8}{42.1}{51.9} & 76.4 \\
\addlinespace[3pt]
\mdc & \cibest{79.2}{78.0}{80.4} & \cibest{89.7}{89.1}{90.4} & \citie{90.8}{88.3}{92.6} & \citie{57.2}{48.6}{65.6} & \cibest{81.8}{80.2}{83.3} & \cibest{87.0}{85.2}{88.8} & \citie{89.3}{88.9}{89.7} & \cibest{84.1}{83.0}{85.1} & \ci{77.1}{73.2}{80.9} & \cibest{61.0}{56.0}{65.9} & 79.7 \\
\bottomrule
\end{tabular}}}
\end{table*}

\section{Does a stronger generalist close the MRI gap?}
\label{sec:voxforge}

\noindent \textbf{Setup.}
On MRI, \mdc on the frozen \nnfvit leaves a gap of 3.2 points to nnU-Net, which \sectionref{sec:results} attributes to
the frozen representation. To test whether stronger pretraining closes it, we
read the frozen \voxforge~\citep{voxforge}, a recent generalist, with \mdc under the same protocol (\sectionref{sec:setup}).
\voxforge is a generalist ViT pretrained on permissively licensed MRI and CT volumes with self-distillation and
cross-modal training curricula. Evaluated frozen against generalist and specialist FMs, it reports the best or tied-best
average rank in segmentation, classification and registration~\citep{voxforge}. It differs from \nnfvit in
architecture, objective and data, so the comparison measures a stronger representation as a whole rather than one
design choice.

\noindent \textbf{On MRI, \voxforge largely closes the gap to full training.}
With \mdc the frozen \voxforge reaches 82.5 mean Dice over the ten MRI tasks, against 79.7 for \nnfvit and 82.9 for
nnU-Net trained from scratch (\figureref{fig:voxforge}). It thus reduces the gap that \nnfvit leaves from 3.2 to 0.4
points. It is significantly better than \nnfvit on five tasks and worse on none, with the largest gains on
TotalSegmentator MRI and ATLAS tumor, where \nnfvit trailed nnU-Net furthest (\tableref{tab:vf-mri}). On TotalSegmentator
MRI the gap shrinks from 13.2 to 2.8 points. \voxforge is significantly below nnU-Net on three tasks, Prostate158, ACDC
and BraTS21, and above it on Hippocampus. A frozen generalist read by a decoder built for its representation therefore
comes close to a network trained from scratch for each task.

\begin{table}[t]
\captionsetup{type=figure}
\floatconts{fig:voxforge}
{\caption{\voxforge read by \mdc on MRI. Per task, \mdc on the frozen \nnfvit and on the frozen
\voxforge minus nnU-Net trained from scratch (dashed line), and the difference of the ten-task means (diamonds). Each
arrow runs from \nnfvit to \voxforge. The columns give the two gaps and the gain of \voxforge over \nnfvit. Per-task values
with intervals and paired tests are in \tableref{tab:vf-mri}.}}
{\includegraphics[width=0.62\linewidth]{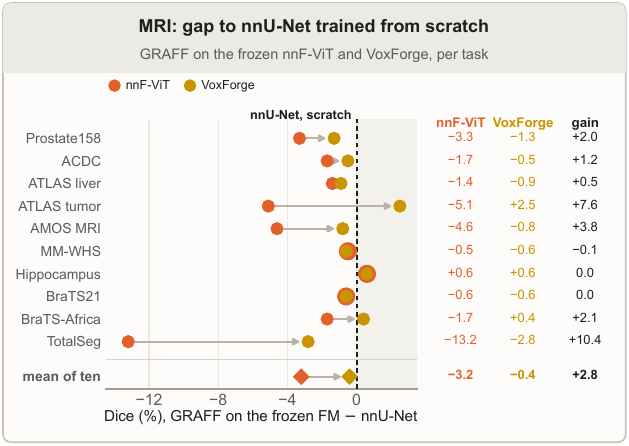}}
\par\bigskip
\captionsetup{type=table}
\floatconts{tab:vf-mri}
{\caption{\voxforge on the ten MRI tasks. \mdc on the frozen \nnfvit and the frozen \voxforge, with nnU-Net ResEnc-L trained from scratch as the reference, each cell as in \tableref{tab:mri}. Green and bold mark the better FM per task and light red an FM that does not differ significantly from it.}}
{\scriptsize\setlength{\tabcolsep}{1.5pt}\renewcommand{\arraystretch}{1.05}\centering
\resizebox{\linewidth}{!}{%
\begin{tabular}{@{}lcccccccccc@{\hspace{6pt}}c@{}}
\toprule
 & Prost. & ACDC & ATLAS L & ATLAS T & AMOS & MM-WHS & Hippo. & BraTS21 & BraTS-A & TS & Mean \\
\midrule
\rowcolor{strip}\multicolumn{12}{@{}l}{\textit{Reference}} \\
\addlinespace[2pt]
\rowcolor{scratchrow}nnU-Net, scratch & \ci{82.5}{81.4}{83.6} & \ci{91.4}{90.9}{91.9} & \ci{92.2}{90.7}{93.4} & \ci{62.3}{54.5}{70.0} & \ci{86.4}{85.2}{87.5} & \ci{87.5}{86.0}{89.0} & \ci{88.7}{88.3}{89.0} & \ci{84.7}{83.6}{85.7} & \ci{78.8}{75.2}{82.3} & \ci{74.2}{69.7}{78.4} & 82.9 \\
\midrule
\rowcolor{strip}\multicolumn{12}{@{}l}{\textit{\mdc on the frozen FM}} \\
\addlinespace[2pt]
\nnfvit & \ci{79.2}{78.0}{80.4} & \ci{89.7}{89.1}{90.4} & \ci{90.8}{88.3}{92.6} & \ci{57.2}{48.6}{65.6} & \ci{81.8}{80.2}{83.3} & \cibest{87.0}{85.2}{88.8} & \cibest{89.3}{88.9}{89.7} & \cibest{84.1}{83.0}{85.1} & \ci{77.1}{73.2}{80.9} & \ci{61.0}{56.0}{65.9} & 79.7 \\
\addlinespace[3pt]
\voxforge & \cibest{81.2}{80.1}{82.2} & \cibest{90.9}{90.3}{91.4} & \cibest{91.3}{89.6}{92.8} & \cibest{64.8}{57.6}{71.8} & \cibest{85.6}{84.3}{86.9} & \citie{86.9}{84.9}{88.7} & \cibest{89.3}{88.9}{89.7} & \cibest{84.1}{83.0}{85.2} & \cibest{79.2}{75.4}{82.6} & \cibest{71.4}{67.2}{75.3} & 82.5 \\
\bottomrule
\end{tabular}}}

\end{table}

\section{Can a frozen generalist outperform modality specialists?}
\label{sec:ct}

\noindent \textbf{Setup.}
We compare the generalists \nnfvit and \voxforge with modality specialists on both modalities, all described in
\sectionref{sec:setup} (\tableref{tab:encoders}). On MRI, the specialists are the CNN and the Swin-B encoder of
\triad~\citep{triad}, both pretrained with SimMIM on MRI alone. Both are hierarchical, so \mdc does not apply, and each
is read by the 3D \unet under the protocol and folds of \sectionref{sec:results}. On CT, the specialists are \spectre and
\voxelfm, and each frozen CT FM is read by \unetr and by \mdc. On both modalities the frozen \nnfcnn with its \unet is
the reference. The four CT tasks are AMOS22, TotalSegmentator with all and with 10\% of the training labels, and
ImageCAS (\tableref{tab:datasets}). The pretraining data of \spectre and \voxelfm overlap with these tasks, which may
favor the specialists.

\begin{figure}[t]
\floatconts{fig:ct}
{\caption{Generalists against specialists. Top, mean Dice over the ten MRI tasks for the generalists \nnfvit, read by
\unetr and by \mdc, and \voxforge, read by \mdc, and the MRI specialists \triad CNN and \triad Swin-B, both pretrained with SimMIM and read by their \unet. Bottom, mean Dice over the four CT tasks for
the generalists \nnfvit and \voxforge and the CT specialists \spectre and \voxelfm, each read by both \unetr and by \mdc. Per-task values are in \tableref{tab:mri}, \tableref{tab:vf-mri} and \tableref{tab:ct} and paired
tests in \appendixref{app:paired}.}}
{\includegraphics[width=0.56\linewidth]{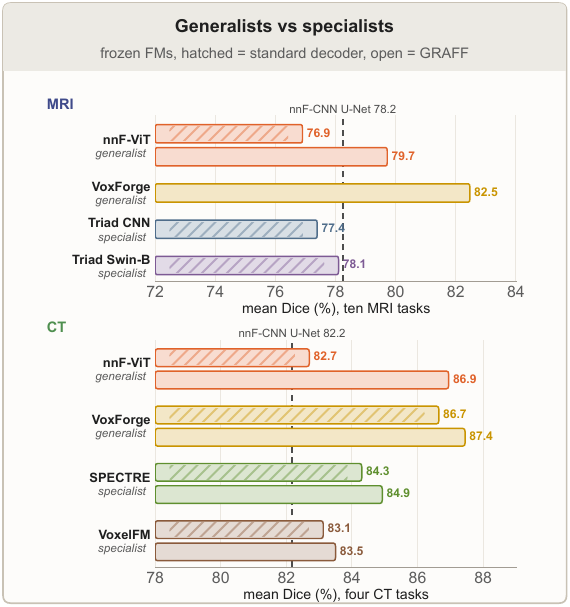}}
\end{figure}

\begin{table*}[t]
\floatconts{tab:ct}
{\caption{The generalists \nnfvit and \voxforge against the CT specialists \spectre and \voxelfm on four CT tasks, each frozen and read by \unetr and by \mdc, with the frozen \nnfcnn \unet as the reference. Each cell gives the mean Dice score and its 95\% bootstrap interval over cases. In each case, the \nnfcnn \unet and the \nnfvit decoders are the mean of three training runs. Per task, green and bold mark the best head of the whole table, over both inputs and all encoders, and light red a head that does not differ significantly from it (two-sided Wilcoxon signed-rank test on the paired per-case Dice, Holm-adjusted over the table, $p \geq 0.05$). $^\dagger$ marks a dataset whose images are in the pretraining data of the encoder, AMOS22 and TotalSegmentator for \spectre and TotalSegmentator for \voxelfm (\sectionref{sec:setup}). TS is TotalSegmentator and ImgCAS ImageCAS. Paired tests are in \tableref{tab:paired-ct} and \tableref{tab:paired-vf-ct}.}}
{\scriptsize\setlength{\tabcolsep}{5pt}\renewcommand{\arraystretch}{1.05}\centering
\begin{tabular}{@{}lcccc@{\hspace{6pt}}c@{}}
\toprule
 & AMOS22 & TS & TS 10\% & ImgCAS & Mean \\
\midrule
\rowcolor{strip}\multicolumn{6}{@{}l}{\textit{Reference}} \\
\addlinespace[2pt]
\nnfcnn (\unet) & \ci{75.8}{73.7}{77.7} & \ci{89.4}{85.8}{92.5} & \ci{82.2}{76.4}{87.0} & \ci{81.3}{80.7}{82.0} & 82.2 \\
\midrule
\rowcolor{strip}\multicolumn{6}{@{}l}{\textit{Tokens only}} \\
\addlinespace[2pt]
\nnfvit (\unetr) & \ci{74.2}{72.4}{76.1} & \ci{89.0}{85.5}{91.9} & \ci{84.2}{79.7}{88.1} & \ci{80.5}{79.9}{81.2} & 82.0 \\
\addlinespace[2pt]
\nnfvit (\mdc) & \ci{84.5}{83.0}{85.9} & \ci{90.7}{87.2}{93.7} & \ci{87.5}{83.5}{90.9} & \ci{83.2}{82.6}{83.8} & 86.5 \\
\addlinespace[5pt]
\voxforge (\unetr) & \ci{86.7}{85.4}{87.8} & \ci{90.5}{87.1}{93.3} & \ci{86.6}{82.3}{90.3} & \ci{81.0}{80.3}{81.7} & 86.2 \\
\addlinespace[2pt]
\voxforge (\mdc) & \ci{87.8}{86.6}{89.0} & \citie{91.5}{88.2}{94.2} & \ci{87.7}{83.6}{91.0} & \ci{82.0}{81.4}{82.6} & 87.2 \\
\addlinespace[5pt]
\spectre (\unetr) & \ci{87.3\seen}{86.1}{88.4} & \ci{85.7\seen}{81.4}{89.5} & \ci{77.8\seen}{72.8}{82.2} & \ci{75.8}{75.2}{76.3} & 81.7 \\
\addlinespace[2pt]
\spectre (\mdc) & \ci{88.3\seen}{87.1}{89.3} & \ci{86.8\seen}{82.7}{90.3} & \ci{79.5\seen}{74.8}{83.5} & \ci{79.2}{78.6}{79.8} & 83.5 \\
\addlinespace[5pt]
\voxelfm (\unetr) & \ci{84.4}{83.0}{85.7} & \ci{84.0\seen}{79.1}{88.3} & \ci{75.4\seen}{69.5}{80.5} & \ci{77.3}{76.8}{77.9} & 80.3 \\
\addlinespace[2pt]
\voxelfm (\mdc) & \ci{86.6}{85.4}{87.8} & \ci{86.4\seen}{82.4}{90.0} & \ci{77.7\seen}{72.2}{82.3} & \ci{80.2}{79.6}{80.7} & 82.7 \\
\midrule
\rowcolor{strip}\multicolumn{6}{@{}l}{\textit{With image access}} \\
\addlinespace[2pt]
\nnfvit (\unetr) & \ci{76.7}{74.7}{78.5} & \ci{89.5}{85.8}{92.5} & \ci{84.5}{79.9}{88.6} & \ci{80.1}{79.4}{80.8} & 82.7 \\
\addlinespace[2pt]
\nnfvit (\mdc) & \ci{85.3}{83.7}{86.7} & \ci{90.6}{87.0}{93.5} & \cibest{88.3}{84.8}{91.3} & \cibest{83.6}{83.0}{84.2} & 86.9 \\
\addlinespace[5pt]
\voxforge (\unetr) & \ci{86.9}{85.6}{88.0} & \ci{91.3}{87.9}{94.1} & \ci{87.0}{82.5}{90.9} & \ci{81.4}{80.8}{82.0} & 86.7 \\
\addlinespace[2pt]
\voxforge (\mdc) & \ci{88.0}{86.8}{89.1} & \cibest{91.7}{88.5}{94.4} & \citie{88.2}{84.3}{91.4} & \ci{81.9}{81.3}{82.6} & 87.4 \\
\addlinespace[5pt]
\spectre (\unetr) & \ci{87.9\seen}{86.7}{89.0} & \ci{87.6\seen}{83.4}{91.2} & \ci{80.5\seen}{75.2}{85.0} & \ci{81.2}{80.6}{81.7} & 84.3 \\
\addlinespace[2pt]
\spectre (\mdc) & \cibest{88.9\seen}{87.8}{89.9} & \ci{88.7\seen}{84.7}{92.1} & \ci{81.1\seen}{76.0}{85.5} & \ci{81.0}{80.4}{81.6} & 84.9 \\
\addlinespace[5pt]
\voxelfm (\unetr) & \ci{85.4}{83.9}{86.7} & \ci{86.9\seen}{82.6}{90.6} & \ci{78.7\seen}{72.7}{83.9} & \ci{81.5}{80.9}{82.0} & 83.1 \\
\addlinespace[2pt]
\voxelfm (\mdc) & \ci{87.3}{86.0}{88.4} & \ci{87.2\seen}{82.9}{90.9} & \ci{78.0\seen}{72.7}{82.7} & \ci{81.5}{80.9}{82.1} & 83.5 \\
\bottomrule
\end{tabular}}
\end{table*}

\noindent \textbf{With \mdc, the generalists outperform the specialists on both modalities.}
On MRI, the generalist \nnfvit read by \unetr reaches 76.9 mean Dice and trails both \triad encoders, which reach 77.4
and 78.1 with their \unet (\figureref{fig:ct}). Read by \mdc it reaches 79.7 and leads them by 2.3 and 1.6 points, and
\voxforge read by \mdc reaches 82.5, 5.1 and 4.4 points above them. Neither \triad encoder exceeds the frozen \nnfcnn
\unet, at 78.2. On CT, the generalist \nnfvit read by \unetr is the weakest of the four FMs (\tableref{tab:ct}). With
\mdc it reaches 86.9 and leads both specialists, by 2.6 and 3.8 points over their \unetr results and by 2.0 and 3.4
points when they are also read by \mdc. All four ViT FMs with \mdc exceed the frozen \nnfcnn. These results support the
observation from natural images that a generalist can match modality specialists, although they do not isolate
generality itself, since the FMs also differ in architecture, size, token size, objective and data. They also show that
a comparison of generalist and specialist FMs depends on the decoder that reads them.

\noindent \textbf{The stronger generalist \voxforge is the strongest frozen FM.}
\voxforge has the highest mean Dice of the four frozen FMs with both decoders (\figureref{fig:ct}). With
\unetr it reaches 86.7, 2.4 points above the best specialist, \spectre, and 4.0 points above \nnfvit. With \mdc it
reaches 87.4, 0.5 points above \nnfvit and 2.5 and 3.9 points above \spectre and \voxelfm. It is significantly better than \spectre on
TotalSegmentator with all and with 10\% of the labels and on ImageCAS, and worse on AMOS22, whose images \spectre saw
during pretraining. It is significantly better than \voxelfm on all four tasks. Against \nnfvit it is better on AMOS22
and worse on ImageCAS, whose coronary arteries are the finest CT structures (\tableref{tab:paired-vf-ct}). On \voxforge, \mdc is significantly
better than \unetr on AMOS22 and ImageCAS.

\section{How \mdc works}
\label{sec:why}

\begin{figure*}[t]
\floatconts{fig:how}
{\caption{(a) Training ladder on \nnfvit from \unetr \noimg to \mdc, each row adding components and retraining the head.
Row 2 is the core of \mdc, with the per-tap LayerNorm, the fusion on the token grid and the upsampling and output stages,
but without the context trunk, the token lifts and the image branch.
Mean Dice over AMOS MRI and MM-WHS (five folds) and over AMOS22 and ImageCAS (three runs), with the gain over the
previous row. (b) Share of the errors of \unetr \noimg that each row removes, beyond (gross) and within (boundary)
2\,mm of the reference boundary. (c) Dice drop when one tap of the trained \mdc \noimg is removed at inference.}}
{\includegraphics[width=\linewidth]{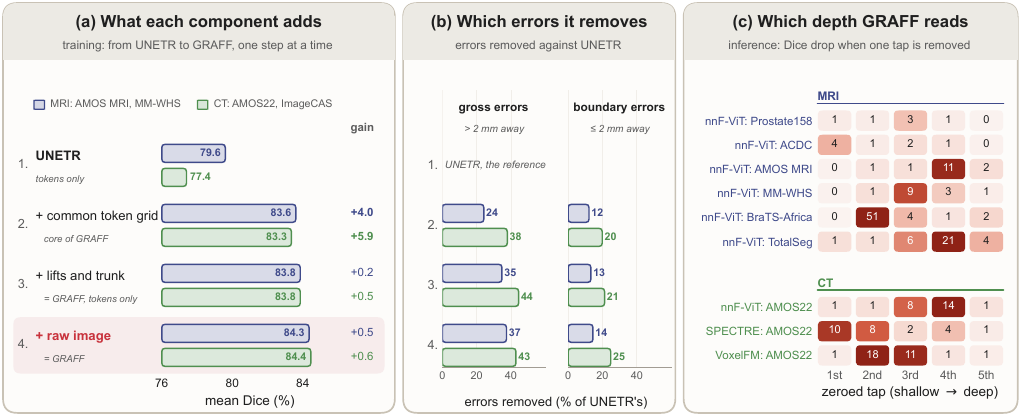}}
\end{figure*}

\noindent \textbf{\mdc outperforms \unetr on every frozen FM.}
With the same frozen encoder and input, \mdc reaches a higher mean Dice than a parameter-matched \unetr on every FM and
modality (\tableref{tab:mri}, \tableref{tab:ct}). On \nnfvit, \spectre and \voxelfm, it is significantly better than
\unetr on 15 of the 22 combinations of encoder and task, and on all 22 with tokens only, and it is never significantly
worse (\appendixref{app:paired}). Of the seven combinations without a significant difference, five lie on
the FMs with large tokens. NSD at 2\,mm favors \mdc on every \nnfvit task and is significantly lower only on ImageCAS
with \spectre, and \mdc never has a significantly higher HD95 (\appendixref{app:surface}).

\noindent \textbf{\mdc reads more from the frozen tokens.}
Without the image branch, \mdc \noimg is significantly better than \unetr \noimg on every task and FM, by 1.1 to 11.6
points on MRI (\tableref{tab:mri}). It reaches 79.3 mean Dice over the ten MRI tasks, 0.4 points below \mdc with the
image, and exceeds \unetr with the image on eight of the ten tasks. Most of the gain thus comes from the tokens rather than from the image branch.

We now test three hypotheses by building \mdc from \unetr one step at a time on \nnfvit and retraining the head at every
step (\figureref{fig:how}a,b). \textbf{(H1)} Most of the gain comes from the core of \mdc, which normalizes all tapped
depths, fuses them on the common token grid and decodes the fused map with learned upsampling stages.
\textbf{(H2)} The gain concentrates mainly in removing gross errors, more than 2\,mm from the reference boundary, since the pointwise
probe suggests that the tokens already separate the structures. \textbf{(H3)} The raw image branch mainly refines boundaries.

The heads of the training ladder (\figureref{fig:how}a) differ only in their components and share the training schedule
of \sectionref{sec:setup}. On \nnfvit, \unetr with tokens only has 9.45M trainable parameters. The core of \mdc
(row 2) applies the per-tap LayerNorm, the concatenation and the $\mathrm{conv}_1$ fusion of \mdc and then its three upsampling
stages of 96, 48 and 32 channels, each with its overlapping transposed convolution and residual block but without a skip
feature, followed by the output stage of \mdc. It has neither trunk nor token lifts and has 2.57M parameters. Adding the
trunk and the lifts gives \mdc with tokens only (9.08M), and adding the gated image branch gives \mdc (9.11M).

\noindent \textbf{H1. The core of \mdc carries most of the gain.}
The second step of the ladder replaces \unetr by the core of \mdc. This head keeps the per-tap LayerNorm, the fusion of
all depths on the token grid, the overlapping upsampling stages and the output stage, and it leaves out the context
trunk, the token lifts and the image branch. It raises the mean Dice from 79.6 to 83.6 on MRI and from 77.4 to 83.3 on
CT, the largest step, with 2.57M parameters against 9.45M for \unetr. The head is also
not the pointwise probe, which has no learned upsampling and no spatial operation. The context trunk and the token lifts add 0.2 and 0.5 points. Their contribution lies less in mean Dice than in
where they act. They raise the share of gross errors removed from 24\% to 35\% on MRI (H2), and on \spectre and
\voxelfm, whose large tokens leave more detail below the token scale, the lifts carry the shallow taps on which the
trained head relies most (\figureref{fig:how}c). The trunk aggregates context on the token grid before any
upsampling, and the lifts are the path by which the finest stages read the shallow depths, each skip feature a linear
function of a single frozen token.

\noindent \textbf{H2. The gain lies in removing gross errors.}
At every step \mdc removes a larger share of the gross errors of \unetr than of its boundary errors
(\figureref{fig:how}b). The core alone removes 24\% of the gross errors on MRI and 38\% on CT, against 12\% and
20\% of the boundary errors, and the full \mdc removes 37\% and 43\% of the gross errors of \unetr \noimg, against 14\%
and 25\% of its boundary errors. The pattern holds across encoders. On AMOS22 CT, \mdc removes 63\% of the gross errors
of \unetr against 28\% of the boundary errors on \nnfvit, 19\% against 6\% on \spectre and 31\% against 8\% on
\voxelfm.

\noindent \textbf{H3. The raw image refines boundaries on CT.}
The raw image adds 0.5 points on MRI and 0.6 on CT. On CT it raises the share of boundary errors removed from 21\% to 25\%
and leaves that of gross errors almost unchanged, whereas on MRI both shares change by at most two points.

\noindent \textbf{The gain depends on the encoder.}
On CT, \mdc gains 4.2 points over \unetr on \nnfvit, whose tokens hold $8^3$ voxels, but 0.6 and 0.4
points on \spectre and \voxelfm, whose tokens hold four and five times as many. With tokens only the gains are 4.5, 1.8
and 2.4 points, consistent with the image restoring detail that large tokens lose. On ImageCAS, whose coronary arteries
are the finest CT structures, \mdc on \nnfvit reaches 83.6 Dice, 2.6 and 2.1 points above \mdc on the specialists. The
objective may also contribute, since masked-autoencoding features are less linearly separable than self-distilled
ones~\citep{he2022mae}, although the FMs also differ in data and architecture.

\noindent \textbf{Which depths the trained head reads.}
Removing one tap at a time from the trained \mdc \noimg at inference shows which depths the head relies on
(\figureref{fig:how}c). On \nnfvit the fourth tap matters most on TotalSegmentator MRI, AMOS22 CT and AMOS MRI, with drops
of 21, 14 and 11 points, the third on MM-WHS and the second on BraTS-Africa. The heads on \spectre and \voxelfm rely on
their shallow taps instead, with drops of 10 and 8 points for the first two taps of \spectre and 18 and 11 for the
second and third of \voxelfm on AMOS22 CT, and \mdc reads these taps through its token lifts. The test measures reliance after training, not how much
information a depth holds uniquely.

\section{Conclusion}
The observations behind vision FMs, one frozen backbone, transformers on par with CNNs and generalists on par with
specialists, have appeared not to transfer to 3D medical segmentation. Our results indicate that the decoder rather than
the representation was largely responsible. For the
controlled nnFoundation pair, a frozen transformer makes more segmentation-relevant information linearly accessible than
its convolutional counterpart, and \mdc exploits it by fusing all tapped depths on a common token grid. On MRI, \mdc is
the best of four decoder designs on the frozen transformer and the only one above the frozen CNN with its \unet, 3.2
points below nnU-Net trained from scratch, and the generalist \voxforge read by \mdc comes within 0.4 points. Read by
\mdc, the generalists outperform modality-specialist FMs on MRI and on CT. With the same encoder and input \mdc
outperforms \unetr on every frozen FM, and building it one component at a time shows that its core, the fusion of all
normalized depths on the common token grid with learned upsampling, gives the largest gain and that \mdc mainly removes
gross errors. Frozen generalist FMs should therefore be evaluated with a decoder built for their representation, and
with such a decoder the observations that motivate them hold.

\bibliographystyle{plainnat}
\bibliography{refs}

\clearpage
\appendix
\section*{\LARGE Supplementary Material}
\addcontentsline{toc}{section}{Supplementary Material}
\vspace{4pt}
\raggedbottom
\renewcommand{\topfraction}{0.95}\renewcommand{\bottomfraction}{0.9}\renewcommand{\textfraction}{0.05}
\renewcommand{\floatpagefraction}{0.85}\setcounter{topnumber}{4}\setcounter{bottomnumber}{4}\setcounter{totalnumber}{8}
\makeatletter\setlength{\@fptop}{0pt}\setlength{\@fpbot}{0pt plus 1fil}\setlength{\@fpsep}{14pt}\makeatother

\FloatBarrier
\section{PyTorch implementation of \mdc}
\label{app:code}

Listing~\ref{lst:lift} gives the isotropic \mdc head in PyTorch, as used for \nnfvit. \texttt{feats} holds the five tapped
blocks on the token grid, ordered from shallow to deep, and \texttt{image} is the input patch. The anisotropic variant for
\spectre replaces the voxel shuffle and the transposed convolutions by their per-axis versions, and the variant for
\voxelfm adds one fixed trilinear resize after the last stage (\sectionref{sec:lift}). For the $14^3$ tokens of \voxelfm the
input is padded to a multiple of the token size and the logits are cropped back.

\begin{lstlisting}[caption={The isotropic \mdc head for $8^3$ tokens and five taps, in PyTorch.}, label={lst:lift}, captionpos=b]
import torch
import torch.nn as nn

def voxel_shuffle(x, r):
    # (B, C r^3, D, H, W) -> (B, C, D r, H r, W r)
    B, Cr, D, H, W = x.shape
    C = Cr // r**3
    x = x.view(B, C, r, r, r, D, H, W).permute(0, 1, 5, 2, 6, 3, 7, 4)
    return x.reshape(B, C, D * r, H * r, W * r)

def conv_block(cin, cout):
    # 3x3x3 convolution, instance norm, LeakyReLU
    return [nn.Conv3d(cin, cout, 3, padding=1),
            nn.InstanceNorm3d(cout, affine=True),
            nn.LeakyReLU(inplace=True)]

class ChannelNorm(nn.Module):
    # LayerNorm over the channels at every voxel
    def __init__(self, c, eps=1e-6):
        super().__init__()
        self.weight = nn.Parameter(torch.ones(c))
        self.bias = nn.Parameter(torch.zeros(c))
        self.eps = eps

    def forward(self, x):
        u = x.mean(1, keepdim=True)
        v = (x - u).pow(2).mean(1, keepdim=True)
        x = (x - u) / torch.sqrt(v + self.eps)
        return self.weight.view(1, -1, 1, 1, 1) * x + self.bias.view(1, -1, 1, 1, 1)

class TokenLift(nn.Module):
    # per-token linear map and voxel shuffle, no spatial operation
    def __init__(self, d, c, r, rank=None):
        super().__init__()
        self.r = r
        if rank:  # low-rank factorization
            self.proj = nn.Sequential(nn.Conv3d(d, rank, 1),
                                      nn.Conv3d(rank, c * r**3, 1))
        else:
            self.proj = nn.Conv3d(d, c * r**3, 1)
        self.norm = nn.InstanceNorm3d(c, affine=True)

    def forward(self, t):
        return self.norm(voxel_shuffle(self.proj(t), self.r))

class ResBlock(nn.Module):
    # two 3x3x3 convolutions with a residual connection
    def __init__(self, cin, cout):
        super().__init__()
        self.net = nn.Sequential(*conv_block(cin, cout)[:3],
                                 nn.Conv3d(cout, cout, 3, padding=1),
                                 nn.InstanceNorm3d(cout, affine=True))
        self.act = nn.LeakyReLU(inplace=True)

    def forward(self, x, res):
        return self.act(res + self.net(x))

class GRAFF(nn.Module):
    def __init__(self, d, n_cls, in_ch=None, c0=128, K=5,
                 ladder=(96, 48, 32), skip=(32, 16, 16)):
        super().__init__()
        # all depths, each normalized, fused on the token grid
        self.norms = nn.ModuleList(ChannelNorm(d) for _ in range(K))
        self.fuse = nn.Conv3d(d * K, c0, 1)
        # context before resolution
        self.trunk = nn.ModuleList(ResBlock(c0, c0) for _ in range(3))
        # token lifts of taps 2, 1, 0 for strides 4, 2, 1
        self.lifts = nn.ModuleList([TokenLift(d, skip[0], 2),
                                    TokenLift(d, skip[1], 4),
                                    TokenLift(d, skip[2], 8, rank=256)])
        self.ups, self.blocks, cin = nn.ModuleList(), nn.ModuleList(), c0
        for cout, cs in zip(ladder, skip):
            self.ups.append(nn.Sequential(nn.ConvTranspose3d(cin, cout, 4, 2, 1),
                                          ChannelNorm(cout), nn.GELU()))
            self.blocks.append(ResBlock(cout + cs, cout))
            cin = cout
        # optional raw-image input through a zero-initialized gate
        self.img = self.gate = None
        if in_ch:
            self.img = nn.Sequential(*conv_block(in_ch, 32), *conv_block(32, 32))
            self.gate = nn.Conv3d(32, cin, 1)
            nn.init.zeros_(self.gate.weight)
            nn.init.zeros_(self.gate.bias)
        self.out = nn.Sequential(*conv_block(cin, cin), nn.Conv3d(cin, n_cls, 1))

    def forward(self, feats, image=None):
        # feats: K tapped blocks on the token grid, shallow to deep
        x = self.fuse(torch.cat([n(f) for n, f in zip(self.norms, feats)], 1))
        for block in self.trunk:
            x = block(x, x)
        for up, block, lift, k in zip(self.ups, self.blocks, self.lifts, (2, 1, 0)):
            x = up(x)
            x = block(torch.cat([x, lift(feats[k])], 1), x)
        if self.gate is not None:
            x = x + self.gate(self.img(image))
        return self.out(x)
\end{lstlisting}

\section{Paired comparisons}
\label{app:paired}

\tableref{tab:paired-mri} and \tableref{tab:paired-ct} test every comparison of the main text on the paired per-case
Dice. With tokens only, \mdc is significantly better than \unetr on all 22 combinations of encoder and task. With the raw
image it is significantly better on 15 and never significantly worse. Of the seven combinations without a significant
difference, five lie on the FMs with large tokens, TotalSegmentator 10\% and ImageCAS on \spectre and TotalSegmentator,
TotalSegmentator 10\% and ImageCAS on \voxelfm, and two on \nnfvit, ATLAS tumor and BraTS-Africa. Against the \nnfcnn
\unet, \mdc on \nnfvit is significantly better on Prostate158, AMOS MRI and TotalSegmentator MRI and on AMOS22,
TotalSegmentator 10\% and ImageCAS CT. It is significantly worse on Hippocampus, BraTS21 and BraTS-Africa, by a median
of at most 0.4 points per case. The raw image raises \unetr more than \mdc on most tasks and on every \spectre and
\voxelfm task but one, where both gain 0.6 points, consistent with \mdc reading more from the tokens alone. On ImageCAS
with \nnfvit the image even lowers the Dice of \unetr significantly, by 0.5 points.

\begin{table}[!htbp]
\floatconts{tab:paired-mri}
{\caption{Paired comparisons, the median per-case Dice difference with its 95\% bootstrap interval over cases (5000 resamples, folds pooled). \sig marks a significant difference (two-sided Wilcoxon signed-rank test on the paired per-case Dice, Holm-adjusted $p < 0.05$, one family per comparison pooled over encoders and tasks). \mdc over a decoder is \mdc minus that decoder with the same input. The raw-image gain is a head with the raw image minus the same head with tokens only. Ten MRI tasks, \nnfvit.}}
{\scriptsize\setlength{\tabcolsep}{2.5pt}\centering
\begin{tabular}{@{}lccccccc@{}}
\toprule
 & \multicolumn{2}{c}{\mdc over, tokens only} & \multicolumn{3}{c}{\mdc over} & \multicolumn{2}{c}{Raw-image gain} \\
\cmidrule(lr){2-3}\cmidrule(lr){4-6}\cmidrule(l){7-8}
Task & \unetr & \dpt & \unetr & \dpt & \begin{tabular}[b]{@{}c@{}}\nnfcnn\\\unet\end{tabular} & \unetr & \mdc \\
\midrule
Prostate158 & \begin{tabular}[t]{@{}c@{}}+2.2\sig\\[-2.5pt]{\tiny [+1.8, +2.6]}\end{tabular} & \begin{tabular}[t]{@{}c@{}}+1.1\sig\\[-2.5pt]{\tiny [+0.5, +1.5]}\end{tabular} & \begin{tabular}[t]{@{}c@{}}+1.9\sig\\[-2.5pt]{\tiny [+1.4, +2.6]}\end{tabular} & \begin{tabular}[t]{@{}c@{}}+2.0\sig\\[-2.5pt]{\tiny [+1.3, +2.5]}\end{tabular} & \begin{tabular}[t]{@{}c@{}}+0.4\sig\\[-2.5pt]{\tiny [$-$0.1, +0.7]}\end{tabular} & \begin{tabular}[t]{@{}c@{}}+0.1\phantom{\sig}\\[-2.5pt]{\tiny [$-$0.3, +0.3]}\end{tabular} & \begin{tabular}[t]{@{}c@{}}$-$0.1\phantom{\sig}\\[-2.5pt]{\tiny [$-$0.4, +0.2]}\end{tabular} \\
ACDC & \begin{tabular}[t]{@{}c@{}}+1.8\sig\\[-2.5pt]{\tiny [+1.6, +2.1]}\end{tabular} & \begin{tabular}[t]{@{}c@{}}+2.4\sig\\[-2.5pt]{\tiny [+2.0, +2.6]}\end{tabular} & \begin{tabular}[t]{@{}c@{}}+0.6\sig\\[-2.5pt]{\tiny [+0.4, +0.7]}\end{tabular} & \begin{tabular}[t]{@{}c@{}}+0.8\sig\\[-2.5pt]{\tiny [+0.6, +1.2]}\end{tabular} & \begin{tabular}[t]{@{}c@{}}+0.0\phantom{\sig}\\[-2.5pt]{\tiny [$-$0.1, +0.3]}\end{tabular} & \begin{tabular}[t]{@{}c@{}}+1.8\sig\\[-2.5pt]{\tiny [+1.6, +2.0]}\end{tabular} & \begin{tabular}[t]{@{}c@{}}+0.6\sig\\[-2.5pt]{\tiny [+0.4, +0.7]}\end{tabular} \\
ATLAS liver & \begin{tabular}[t]{@{}c@{}}+1.3\sig\\[-2.5pt]{\tiny [+0.9, +1.4]}\end{tabular} & \begin{tabular}[t]{@{}c@{}}+1.5\sig\\[-2.5pt]{\tiny [+1.0, +2.3]}\end{tabular} & \begin{tabular}[t]{@{}c@{}}+0.8\sig\\[-2.5pt]{\tiny [+0.6, +1.2]}\end{tabular} & \begin{tabular}[t]{@{}c@{}}+1.0\sig\\[-2.5pt]{\tiny [+0.7, +1.2]}\end{tabular} & \begin{tabular}[t]{@{}c@{}}$-$0.1\phantom{\sig}\\[-2.5pt]{\tiny [$-$0.2, +0.1]}\end{tabular} & \begin{tabular}[t]{@{}c@{}}+0.2\phantom{\sig}\\[-2.5pt]{\tiny [$-$0.1, +0.4]}\end{tabular} & \begin{tabular}[t]{@{}c@{}}+0.0\phantom{\sig}\\[-2.5pt]{\tiny [$-$0.1, +0.1]}\end{tabular} \\
ATLAS tumor & \begin{tabular}[t]{@{}c@{}}+4.4\sig\\[-2.5pt]{\tiny [+2.0, +7.0]}\end{tabular} & \begin{tabular}[t]{@{}c@{}}+3.9\phantom{\sig}\\[-2.5pt]{\tiny [$-$0.1, +14.9]}\end{tabular} & \begin{tabular}[t]{@{}c@{}}+1.9\phantom{\sig}\\[-2.5pt]{\tiny [$-$0.7, +5.6]}\end{tabular} & \begin{tabular}[t]{@{}c@{}}+3.6\sig\\[-2.5pt]{\tiny [+1.7, +5.6]}\end{tabular} & \begin{tabular}[t]{@{}c@{}}+0.1\phantom{\sig}\\[-2.5pt]{\tiny [$-$1.1, +2.4]}\end{tabular} & \begin{tabular}[t]{@{}c@{}}$-$0.2\phantom{\sig}\\[-2.5pt]{\tiny [$-$1.2, +1.6]}\end{tabular} & \begin{tabular}[t]{@{}c@{}}+0.0\phantom{\sig}\\[-2.5pt]{\tiny [$-$0.5, +0.4]}\end{tabular} \\
AMOS MRI & \begin{tabular}[t]{@{}c@{}}+4.8\sig\\[-2.5pt]{\tiny [+4.0, +5.3]}\end{tabular} & \begin{tabular}[t]{@{}c@{}}+7.0\sig\\[-2.5pt]{\tiny [+6.5, +8.5]}\end{tabular} & \begin{tabular}[t]{@{}c@{}}+4.6\sig\\[-2.5pt]{\tiny [+3.6, +5.5]}\end{tabular} & \begin{tabular}[t]{@{}c@{}}+4.2\sig\\[-2.5pt]{\tiny [+3.7, +5.7]}\end{tabular} & \begin{tabular}[t]{@{}c@{}}+1.8\sig\\[-2.5pt]{\tiny [+0.7, +2.9]}\end{tabular} & \begin{tabular}[t]{@{}c@{}}$-$0.1\phantom{\sig}\\[-2.5pt]{\tiny [$-$0.5, +0.5]}\end{tabular} & \begin{tabular}[t]{@{}c@{}}+0.6\phantom{\sig}\\[-2.5pt]{\tiny [+0.1, +1.1]}\end{tabular} \\
MM-WHS & \begin{tabular}[t]{@{}c@{}}+2.2\sig\\[-2.5pt]{\tiny [+1.3, +3.0]}\end{tabular} & \begin{tabular}[t]{@{}c@{}}+1.2\sig\\[-2.5pt]{\tiny [+0.6, +3.1]}\end{tabular} & \begin{tabular}[t]{@{}c@{}}+2.9\sig\\[-2.5pt]{\tiny [+1.4, +3.9]}\end{tabular} & \begin{tabular}[t]{@{}c@{}}+1.0\sig\\[-2.5pt]{\tiny [+0.1, +2.5]}\end{tabular} & \begin{tabular}[t]{@{}c@{}}+0.1\phantom{\sig}\\[-2.5pt]{\tiny [$-$0.4, +1.2]}\end{tabular} & \begin{tabular}[t]{@{}c@{}}$-$0.0\phantom{\sig}\\[-2.5pt]{\tiny [$-$0.1, +0.4]}\end{tabular} & \begin{tabular}[t]{@{}c@{}}+0.2\phantom{\sig}\\[-2.5pt]{\tiny [+0.0, +0.8]}\end{tabular} \\
Hippocampus & \begin{tabular}[t]{@{}c@{}}+1.1\sig\\[-2.5pt]{\tiny [+0.9, +1.3]}\end{tabular} & \begin{tabular}[t]{@{}c@{}}+0.5\sig\\[-2.5pt]{\tiny [+0.3, +0.7]}\end{tabular} & \begin{tabular}[t]{@{}c@{}}+0.3\sig\\[-2.5pt]{\tiny [+0.1, +0.4]}\end{tabular} & \begin{tabular}[t]{@{}c@{}}+0.2\sig\\[-2.5pt]{\tiny [$-$0.0, +0.4]}\end{tabular} & \begin{tabular}[t]{@{}c@{}}$-$0.2\sig\\[-2.5pt]{\tiny [$-$0.4, $-$0.1]}\end{tabular} & \begin{tabular}[t]{@{}c@{}}+1.9\sig\\[-2.5pt]{\tiny [+1.6, +2.2]}\end{tabular} & \begin{tabular}[t]{@{}c@{}}+1.1\sig\\[-2.5pt]{\tiny [+1.0, +1.2]}\end{tabular} \\
BraTS21 & \begin{tabular}[t]{@{}c@{}}+1.4\sig\\[-2.5pt]{\tiny [+1.4, +1.6]}\end{tabular} & \begin{tabular}[t]{@{}c@{}}+0.9\sig\\[-2.5pt]{\tiny [+0.8, +1.0]}\end{tabular} & \begin{tabular}[t]{@{}c@{}}+0.1\sig\\[-2.5pt]{\tiny [+0.1, +0.2]}\end{tabular} & \begin{tabular}[t]{@{}c@{}}+0.2\sig\\[-2.5pt]{\tiny [+0.2, +0.3]}\end{tabular} & \begin{tabular}[t]{@{}c@{}}$-$0.1\sig\\[-2.5pt]{\tiny [$-$0.2, $-$0.1]}\end{tabular} & \begin{tabular}[t]{@{}c@{}}+2.3\sig\\[-2.5pt]{\tiny [+2.2, +2.5]}\end{tabular} & \begin{tabular}[t]{@{}c@{}}+1.1\sig\\[-2.5pt]{\tiny [+1.0, +1.2]}\end{tabular} \\
BraTS-Africa & \begin{tabular}[t]{@{}c@{}}+2.0\sig\\[-2.5pt]{\tiny [+1.3, +2.7]}\end{tabular} & \begin{tabular}[t]{@{}c@{}}+0.6\phantom{\sig}\\[-2.5pt]{\tiny [+0.0, +1.1]}\end{tabular} & \begin{tabular}[t]{@{}c@{}}+0.2\phantom{\sig}\\[-2.5pt]{\tiny [$-$0.2, +0.6]}\end{tabular} & \begin{tabular}[t]{@{}c@{}}+0.0\phantom{\sig}\\[-2.5pt]{\tiny [$-$0.3, +0.4]}\end{tabular} & \begin{tabular}[t]{@{}c@{}}$-$0.4\sig\\[-2.5pt]{\tiny [$-$0.7, $-$0.1]}\end{tabular} & \begin{tabular}[t]{@{}c@{}}+1.5\sig\\[-2.5pt]{\tiny [+1.2, +2.1]}\end{tabular} & \begin{tabular}[t]{@{}c@{}}+0.3\phantom{\sig}\\[-2.5pt]{\tiny [$-$0.1, +0.6]}\end{tabular} \\
TotalSeg MRI & \begin{tabular}[t]{@{}c@{}}+9.5\sig\\[-2.5pt]{\tiny [+7.8, +11.5]}\end{tabular} & -- & \begin{tabular}[t]{@{}c@{}}+8.9\sig\\[-2.5pt]{\tiny [+7.1, +10.6]}\end{tabular} & -- & \begin{tabular}[t]{@{}c@{}}+8.4\sig\\[-2.5pt]{\tiny [+5.1, +12.3]}\end{tabular} & \begin{tabular}[t]{@{}c@{}}+1.8\sig\\[-2.5pt]{\tiny [+1.2, +3.0]}\end{tabular} & \begin{tabular}[t]{@{}c@{}}+1.0\sig\\[-2.5pt]{\tiny [+0.7, +1.7]}\end{tabular} \\
\bottomrule
\end{tabular}}
\end{table}

\begin{table}[!htbp]
\floatconts{tab:paired-ct}
{\caption{Paired comparisons on the four CT tasks for \nnfvit and the two specialists, as in \tableref{tab:paired-mri}. The \nnfcnn \unet was run with \nnfvit only.}}
{\scriptsize\setlength{\tabcolsep}{2.5pt}\centering
\begin{tabular}{@{}lccccc@{}}
\toprule
 & \multicolumn{1}{c}{\mdc over, tokens only} & \multicolumn{2}{c}{\mdc over} & \multicolumn{2}{c}{Raw-image gain} \\
\cmidrule(lr){2-2}\cmidrule(lr){3-4}\cmidrule(l){5-6}
Task & \unetr & \unetr & \begin{tabular}[b]{@{}c@{}}\nnfcnn\\\unet\end{tabular} & \unetr & \mdc \\
\midrule
\rowcolor{strip}\multicolumn{6}{@{}l}{\textit{\nnfvit}} \\
AMOS22 & \begin{tabular}[t]{@{}c@{}}+10.1\sig\\[-2.5pt]{\tiny [+8.9, +11.0]}\end{tabular} & \begin{tabular}[t]{@{}c@{}}+7.8\sig\\[-2.5pt]{\tiny [+7.3, +8.6]}\end{tabular} & \begin{tabular}[t]{@{}c@{}}+8.2\sig\\[-2.5pt]{\tiny [+7.4, +9.8]}\end{tabular} & \begin{tabular}[t]{@{}c@{}}+2.7\sig\\[-2.5pt]{\tiny [+1.8, +3.4]}\end{tabular} & \begin{tabular}[t]{@{}c@{}}+0.7\sig\\[-2.5pt]{\tiny [+0.5, +1.0]}\end{tabular} \\
TotalSeg & \begin{tabular}[t]{@{}c@{}}+1.4\sig\\[-2.5pt]{\tiny [+1.2, +1.8]}\end{tabular} & \begin{tabular}[t]{@{}c@{}}+1.0\sig\\[-2.5pt]{\tiny [+0.8, +1.3]}\end{tabular} & \begin{tabular}[t]{@{}c@{}}+1.2\phantom{\sig}\\[-2.5pt]{\tiny [+0.6, +1.9]}\end{tabular} & \begin{tabular}[t]{@{}c@{}}+0.8\sig\\[-2.5pt]{\tiny [+0.6, +0.9]}\end{tabular} & \begin{tabular}[t]{@{}c@{}}+0.4\phantom{\sig}\\[-2.5pt]{\tiny [+0.3, +0.6]}\end{tabular} \\
TotalSeg 10\% & \begin{tabular}[t]{@{}c@{}}+2.6\sig\\[-2.5pt]{\tiny [+1.6, +4.5]}\end{tabular} & \begin{tabular}[t]{@{}c@{}}+1.7\sig\\[-2.5pt]{\tiny [+1.1, +5.3]}\end{tabular} & \begin{tabular}[t]{@{}c@{}}+3.1\sig\\[-2.5pt]{\tiny [+1.6, +5.1]}\end{tabular} & \begin{tabular}[t]{@{}c@{}}+0.6\phantom{\sig}\\[-2.5pt]{\tiny [+0.2, +1.1]}\end{tabular} & \begin{tabular}[t]{@{}c@{}}+0.3\phantom{\sig}\\[-2.5pt]{\tiny [+0.1, +0.7]}\end{tabular} \\
ImageCAS & \begin{tabular}[t]{@{}c@{}}+2.3\sig\\[-2.5pt]{\tiny [+2.1, +2.5]}\end{tabular} & \begin{tabular}[t]{@{}c@{}}+3.2\sig\\[-2.5pt]{\tiny [+3.0, +3.4]}\end{tabular} & \begin{tabular}[t]{@{}c@{}}+2.0\sig\\[-2.5pt]{\tiny [+1.8, +2.3]}\end{tabular} & \begin{tabular}[t]{@{}c@{}}$-$0.5\sig\\[-2.5pt]{\tiny [$-$0.6, $-$0.3]}\end{tabular} & \begin{tabular}[t]{@{}c@{}}+0.5\sig\\[-2.5pt]{\tiny [+0.4, +0.6]}\end{tabular} \\
\midrule
\rowcolor{strip}\multicolumn{6}{@{}l}{\textit{\spectre}} \\
AMOS22 & \begin{tabular}[t]{@{}c@{}}+0.9\sig\\[-2.5pt]{\tiny [+0.7, +1.0]}\end{tabular} & \begin{tabular}[t]{@{}c@{}}+0.9\sig\\[-2.5pt]{\tiny [+0.6, +1.1]}\end{tabular} &  & \begin{tabular}[t]{@{}c@{}}+0.6\sig\\[-2.5pt]{\tiny [+0.4, +0.8]}\end{tabular} & \begin{tabular}[t]{@{}c@{}}+0.6\sig\\[-2.5pt]{\tiny [+0.4, +0.8]}\end{tabular} \\
TotalSeg & \begin{tabular}[t]{@{}c@{}}+1.0\sig\\[-2.5pt]{\tiny [+0.9, +1.1]}\end{tabular} & \begin{tabular}[t]{@{}c@{}}+0.6\sig\\[-2.5pt]{\tiny [+0.2, +1.2]}\end{tabular} &  & \begin{tabular}[t]{@{}c@{}}+2.0\sig\\[-2.5pt]{\tiny [+1.8, +2.2]}\end{tabular} & \begin{tabular}[t]{@{}c@{}}+1.6\sig\\[-2.5pt]{\tiny [+1.1, +2.1]}\end{tabular} \\
TotalSeg 10\% & \begin{tabular}[t]{@{}c@{}}+1.0\sig\\[-2.5pt]{\tiny [+0.5, +1.6]}\end{tabular} & \begin{tabular}[t]{@{}c@{}}+0.3\phantom{\sig}\\[-2.5pt]{\tiny [$-$0.3, +0.9]}\end{tabular} &  & \begin{tabular}[t]{@{}c@{}}+2.8\sig\\[-2.5pt]{\tiny [+2.3, +3.9]}\end{tabular} & \begin{tabular}[t]{@{}c@{}}+2.3\sig\\[-2.5pt]{\tiny [+1.2, +2.7]}\end{tabular} \\
ImageCAS & \begin{tabular}[t]{@{}c@{}}+3.4\sig\\[-2.5pt]{\tiny [+3.1, +3.7]}\end{tabular} & \begin{tabular}[t]{@{}c@{}}$-$0.2\phantom{\sig}\\[-2.5pt]{\tiny [$-$0.4, +0.0]}\end{tabular} &  & \begin{tabular}[t]{@{}c@{}}+5.5\sig\\[-2.5pt]{\tiny [+5.0, +5.6]}\end{tabular} & \begin{tabular}[t]{@{}c@{}}+1.8\sig\\[-2.5pt]{\tiny [+1.5, +2.0]}\end{tabular} \\
\midrule
\rowcolor{strip}\multicolumn{6}{@{}l}{\textit{\voxelfm}} \\
AMOS22 & \begin{tabular}[t]{@{}c@{}}+2.1\sig\\[-2.5pt]{\tiny [+1.8, +2.4]}\end{tabular} & \begin{tabular}[t]{@{}c@{}}+1.3\sig\\[-2.5pt]{\tiny [+1.2, +1.7]}\end{tabular} &  & \begin{tabular}[t]{@{}c@{}}+1.1\sig\\[-2.5pt]{\tiny [+0.7, +1.4]}\end{tabular} & \begin{tabular}[t]{@{}c@{}}+0.6\sig\\[-2.5pt]{\tiny [+0.4, +0.7]}\end{tabular} \\
TotalSeg & \begin{tabular}[t]{@{}c@{}}+1.6\sig\\[-2.5pt]{\tiny [+1.4, +1.9]}\end{tabular} & \begin{tabular}[t]{@{}c@{}}+0.2\phantom{\sig}\\[-2.5pt]{\tiny [$-$0.0, +0.7]}\end{tabular} &  & \begin{tabular}[t]{@{}c@{}}+2.0\sig\\[-2.5pt]{\tiny [+1.8, +2.5]}\end{tabular} & \begin{tabular}[t]{@{}c@{}}+0.9\phantom{\sig}\\[-2.5pt]{\tiny [+0.6, +1.1]}\end{tabular} \\
TotalSeg 10\% & \begin{tabular}[t]{@{}c@{}}+1.6\sig\\[-2.5pt]{\tiny [+0.8, +2.6]}\end{tabular} & \begin{tabular}[t]{@{}c@{}}$-$0.5\phantom{\sig}\\[-2.5pt]{\tiny [$-$1.3, +0.0]}\end{tabular} &  & \begin{tabular}[t]{@{}c@{}}+3.2\sig\\[-2.5pt]{\tiny [+2.6, +4.1]}\end{tabular} & \begin{tabular}[t]{@{}c@{}}+0.8\phantom{\sig}\\[-2.5pt]{\tiny [$-$0.1, +1.4]}\end{tabular} \\
ImageCAS & \begin{tabular}[t]{@{}c@{}}+2.8\sig\\[-2.5pt]{\tiny [+2.6, +3.0]}\end{tabular} & \begin{tabular}[t]{@{}c@{}}+0.0\phantom{\sig}\\[-2.5pt]{\tiny [$-$0.1, +0.2]}\end{tabular} &  & \begin{tabular}[t]{@{}c@{}}+4.0\sig\\[-2.5pt]{\tiny [+3.6, +4.2]}\end{tabular} & \begin{tabular}[t]{@{}c@{}}+1.3\sig\\[-2.5pt]{\tiny [+1.1, +1.5]}\end{tabular} \\
\bottomrule
\end{tabular}}
\end{table}

\begin{table}[!htbp]
\floatconts{tab:paired-vf-ct}
{\caption{Paired comparisons of \voxforge on the four CT tasks, as in \tableref{tab:paired-mri}. \mdc on \voxforge minus \mdc on each other FM, and minus \unetr on \voxforge.}}
{\scriptsize\setlength{\tabcolsep}{4pt}\centering
\begin{tabular}{@{}lcccc@{}}
\toprule
 & \multicolumn{3}{c}{\mdc on \voxforge minus \mdc on} & \multicolumn{1}{c}{minus} \\
\cmidrule(lr){2-4}\cmidrule(l){5-5}
Task & \nnfvit & \spectre & \voxelfm & \unetr \\
\midrule
AMOS22 & \begin{tabular}[t]{@{}c@{}}+2.4\sig\\[-2.5pt]{\tiny [+1.3, +3.6]}\end{tabular} & \begin{tabular}[t]{@{}c@{}}$-$0.5\sig\\[-2.5pt]{\tiny [$-$0.9, $-$0.2]}\end{tabular} & \begin{tabular}[t]{@{}c@{}}+0.6\sig\\[-2.5pt]{\tiny [+0.4, +0.8]}\end{tabular} & \begin{tabular}[t]{@{}c@{}}+1.0\sig\\[-2.5pt]{\tiny [+0.6, +1.2]}\end{tabular} \\
TotalSeg & \begin{tabular}[t]{@{}c@{}}+0.2\phantom{\sig}\\[-2.5pt]{\tiny [+0.0, +0.8]}\end{tabular} & \begin{tabular}[t]{@{}c@{}}+2.5\sig\\[-2.5pt]{\tiny [+1.5, +3.6]}\end{tabular} & \begin{tabular}[t]{@{}c@{}}+3.4\sig\\[-2.5pt]{\tiny [+2.1, +6.1]}\end{tabular} & \begin{tabular}[t]{@{}c@{}}+0.2\phantom{\sig}\\[-2.5pt]{\tiny [+0.1, +0.4]}\end{tabular} \\
TotalSeg 10\% & \begin{tabular}[t]{@{}c@{}}+0.0\phantom{\sig}\\[-2.5pt]{\tiny [$-$0.5, +0.5]}\end{tabular} & \begin{tabular}[t]{@{}c@{}}+5.4\sig\\[-2.5pt]{\tiny [+4.0, +7.6]}\end{tabular} & \begin{tabular}[t]{@{}c@{}}+8.0\sig\\[-2.5pt]{\tiny [+5.9, +11.4]}\end{tabular} & \begin{tabular}[t]{@{}c@{}}+0.3\phantom{\sig}\\[-2.5pt]{\tiny [+0.1, +0.7]}\end{tabular} \\
ImageCAS & \begin{tabular}[t]{@{}c@{}}$-$1.6\sig\\[-2.5pt]{\tiny [$-$1.8, $-$1.4]}\end{tabular} & \begin{tabular}[t]{@{}c@{}}+1.1\sig\\[-2.5pt]{\tiny [+0.9, +1.4]}\end{tabular} & \begin{tabular}[t]{@{}c@{}}+0.7\sig\\[-2.5pt]{\tiny [+0.5, +1.0]}\end{tabular} & \begin{tabular}[t]{@{}c@{}}+0.5\sig\\[-2.5pt]{\tiny [+0.4, +0.6]}\end{tabular} \\
\bottomrule
\end{tabular}}
\end{table}

\section{Compute}
\label{app:compute}

\tableref{tab:compute} gives the cost of every head on AMOS MRI and AMOS22 CT, measured on one GPU with the patch and
batch of the plans. On the generalists the frozen encoder takes 86\% to 93\% of the forward FLOPs with \mdc, so the head
barely changes the training time. On \nnfvit and \voxforge, \mdc needs about 40\% fewer head FLOPs than \unetr and less
memory at inference, with a training step at most 2\% longer. On the smaller specialists the encoder takes only 24\% to
33\%, so the head matters more. On \voxelfm \mdc is cheaper in every column. On \spectre, with its anisotropic
$8\times16\times16$ tokens, a training step of \mdc takes 55\% longer. A profile of one training step places this cost
at full resolution. To match \unetr in size, the \spectre \mdc ends with a 48-channel stage on the full patch, against 32
channels on \nnfvit, and its last upsampling stage, transposed convolution and output block take 31\,ms of the 59\,ms
forward pass of the head. Most of the extra time is spent in memory-bound operations on these large activations rather
than in arithmetic. Per step, element-wise operations and reductions take 56 against 17\,ms for \unetr, normalizations
48 against 37\,ms and convolutions 31 against 19\,ms.

A head on a frozen FM trains about 9 to 15M parameters, against 141M for nnU-Net trained from scratch. On AMOS MRI the
\mdc head trains in 5.6 GPU-hours on \nnfvit and 3.5 on \voxforge, against 17.5 for nnU-Net, and the frozen encoder can
be shared by every task.

\begin{table}[t]
\floatconts{tab:compute}
{\caption{Compute on one H200 in mixed precision, at the patch and per-GPU batch of the plans (2). Params (M) are the trainable parameters, which for a head on a frozen FM are those of the head. GFLOPs are those of the head per patch at batch 1, and for nnU-Net those of the whole network. Encoder share is the fraction of the forward FLOPs spent in the frozen encoder. The training step is timed with its peak memory, and inference on one patch. GPU-h is the step time times the iterations of each recipe, 75{,}000 for a head and 250{,}000 (1000 epochs) for nnU-Net. Each \mdc row gives its change against \unetr on the same encoder, green where \mdc is cheaper by 5\% or more and red where it is more expensive by 5\% or more.}}
{\scriptsize\setlength{\tabcolsep}{2.2pt}\renewcommand{\arraystretch}{1.12}\centering
\begin{tabular}{@{}llrrrrrrrr@{}}
\toprule
 & & & & & \multicolumn{2}{c}{Training step} & \multicolumn{2}{c}{Inference, one patch} & \\
\cmidrule(lr){6-7}\cmidrule(lr){8-9}
Encoder & Head & Params (M) & GFLOPs & Encoder share & Time (ms) & Mem.\ (GB) & Time (ms) & Mem.\ (GB) & GPU-h \\
\midrule
\rowcolor{strip}\multicolumn{10}{@{}l}{\textit{AMOS MRI}} \\
\addlinespace[1pt]
\nnfvit & \unetr & 9.5 & 1689\makebox[2.6em]{} & 86\% & 266\makebox[2.6em]{} & 13.6\makebox[2.6em]{} & 110\makebox[2.6em]{} & 6.5\makebox[2.6em]{} & 5.5 \\
 & \mdc & 9.1 & 989\makebox[2.6em][l]{\,\tiny\textcolor{green!45!black}{($-$41\%)}} & 91\% & 271\makebox[2.6em][l]{\,\tiny\textcolor{black!50}{(+2\%)}} & 12.1\makebox[2.6em][l]{\,\tiny\textcolor{green!45!black}{($-$12\%)}} & 113\makebox[2.6em][l]{\,\tiny\textcolor{black!50}{(+3\%)}} & 4.1\makebox[2.6em][l]{\,\tiny\textcolor{green!45!black}{($-$37\%)}} & 5.6 \\
\addlinespace[2pt]
\voxforge & \unetr & 9.6 & 1291\makebox[2.6em]{} & 79\% & 164\makebox[2.6em]{} & 10.4\makebox[2.6em]{} & 60\makebox[2.6em]{} & 4.9\makebox[2.6em]{} & 3.4 \\
 & \mdc & 9.3 & 757\makebox[2.6em][l]{\,\tiny\textcolor{green!45!black}{($-$41\%)}} & 86\% & 168\makebox[2.6em][l]{\,\tiny\textcolor{black!50}{(+2\%)}} & 9.2\makebox[2.6em][l]{\,\tiny\textcolor{green!45!black}{($-$12\%)}} & 63\makebox[2.6em][l]{\,\tiny\textcolor{black!50}{(+5\%)}} & 3.0\makebox[2.6em][l]{\,\tiny\textcolor{green!45!black}{($-$38\%)}} & 3.5 \\
\addlinespace[2pt]
\multicolumn{2}{@{}l}{nnU-Net, scratch} & 141.4 & 5218\makebox[2.6em]{} & -- & 252\makebox[2.6em]{} & 18.4\makebox[2.6em]{} & 49\makebox[2.6em]{} & 3.4\makebox[2.6em]{} & 17.5 \\
\midrule
\rowcolor{strip}\multicolumn{10}{@{}l}{\textit{AMOS22 CT}} \\
\addlinespace[1pt]
\nnfvit & \unetr & 9.5 & 2440\makebox[2.6em]{} & 88\% & 412\makebox[2.6em]{} & 18.7\makebox[2.6em]{} & 167\makebox[2.6em]{} & 8.4\makebox[2.6em]{} & 8.6 \\
 & \mdc & 9.1 & 1428\makebox[2.6em][l]{\,\tiny\textcolor{green!45!black}{($-$41\%)}} & 93\% & 421\makebox[2.6em][l]{\,\tiny\textcolor{black!50}{(+2\%)}} & 16.4\makebox[2.6em][l]{\,\tiny\textcolor{green!45!black}{($-$12\%)}} & 172\makebox[2.6em][l]{\,\tiny\textcolor{black!50}{(+3\%)}} & 4.9\makebox[2.6em][l]{\,\tiny\textcolor{green!45!black}{($-$42\%)}} & 8.8 \\
\addlinespace[2pt]
\voxforge & \unetr & 9.6 & 1252\makebox[2.6em]{} & 79\% & 159\makebox[2.6em]{} & 10.1\makebox[2.6em]{} & 58\makebox[2.6em]{} & 4.8\makebox[2.6em]{} & 3.3 \\
 & \mdc & 9.3 & 734\makebox[2.6em][l]{\,\tiny\textcolor{green!45!black}{($-$41\%)}} & 86\% & 162\makebox[2.6em][l]{\,\tiny\textcolor{black!50}{(+2\%)}} & 8.9\makebox[2.6em][l]{\,\tiny\textcolor{green!45!black}{($-$12\%)}} & 61\makebox[2.6em][l]{\,\tiny\textcolor{black!50}{(+4\%)}} & 3.0\makebox[2.6em][l]{\,\tiny\textcolor{green!45!black}{($-$38\%)}} & 3.4 \\
\addlinespace[2pt]
\spectre & \unetr & 14.3 & 1307\makebox[2.6em]{} & 37\% & 122\makebox[2.6em]{} & 9.9\makebox[2.6em]{} & 44\makebox[2.6em]{} & 4.5\makebox[2.6em]{} & 2.5 \\
 & \mdc & 14.3 & 1525\makebox[2.6em][l]{\,\tiny\textcolor{red!70!black}{(+17\%)}} & 33\% & 189\makebox[2.6em][l]{\,\tiny\textcolor{red!70!black}{(+55\%)}} & 12.4\makebox[2.6em][l]{\,\tiny\textcolor{red!70!black}{(+25\%)}} & 55\makebox[2.6em][l]{\,\tiny\textcolor{red!70!black}{(+23\%)}} & 3.2\makebox[2.6em][l]{\,\tiny\textcolor{green!45!black}{($-$29\%)}} & 3.9 \\
\addlinespace[2pt]
\voxelfm & \unetr & 14.7 & 1652\makebox[2.6em]{} & 12\% & 156\makebox[2.6em]{} & 12.2\makebox[2.6em]{} & 53\makebox[2.6em]{} & 4.7\makebox[2.6em]{} & 3.2 \\
 & \mdc & 14.7 & 687\makebox[2.6em][l]{\,\tiny\textcolor{green!45!black}{($-$58\%)}} & 24\% & 116\makebox[2.6em][l]{\,\tiny\textcolor{green!45!black}{($-$25\%)}} & 6.3\makebox[2.6em][l]{\,\tiny\textcolor{green!45!black}{($-$48\%)}} & 36\makebox[2.6em][l]{\,\tiny\textcolor{green!45!black}{($-$31\%)}} & 1.8\makebox[2.6em][l]{\,\tiny\textcolor{green!45!black}{($-$61\%)}} & 2.4 \\
\bottomrule
\end{tabular}}
\end{table}

\section{Boundary-aware metrics}
\label{app:surface}

\tableref{tab:surface} reports NSD at 2\,mm and HD95 for every encoder and task, computed from the same predictions as
the Dice. NSD favors \mdc on every \nnfvit task and is significantly lower only on ImageCAS with \spectre. HD95 is averaged over the classes that both heads segment, since a class missed by one head has no
defined distance. \mdc reduces HD95 significantly on 9 of 22 combinations, and with tokens only on 18,
and it is never significantly worse.

\begin{table}[!htbp]
\floatconts{tab:surface}
{\caption{Boundary-aware metrics, \mdc against \unetr on the same frozen encoder and input. Median paired per-case difference with its 95\% bootstrap interval. NSD at 2\,mm is averaged over the classes present in reference or prediction, and HD95 over the classes that both heads segment, with the reference HD95 minus that of \mdc, so positive values favor \mdc in both. \sig marks a Holm-corrected Wilcoxon $p < 0.05$.}}
{\scriptsize\setlength{\tabcolsep}{4pt}\centering
\begin{tabular}{@{}lcccc@{}}
\toprule
\rowcolor{strip}\multicolumn{5}{@{}l}{\nnfvit} \\
 & \multicolumn{2}{c}{NSD at 2\,mm (points)} & \multicolumn{2}{c}{HD95 reduction (mm)} \\
\cmidrule(lr){2-3}\cmidrule(l){4-5}
{} & full decoder & tokens only & full decoder & tokens only \\
\midrule
Prostate158 & \begin{tabular}[t]{@{}c@{}}+2.9\sig\\[-2.5pt]{\tiny[+2.2, +3.3]}\end{tabular} & \begin{tabular}[t]{@{}c@{}}+2.9\sig\\[-2.5pt]{\tiny[+1.7, +3.7]}\end{tabular} & \begin{tabular}[t]{@{}c@{}}+0.4\sig\\[-2.5pt]{\tiny[+0.2, +0.6]}\end{tabular} & \begin{tabular}[t]{@{}c@{}}+0.4\sig\\[-2.5pt]{\tiny[+0.3, +0.5]}\end{tabular} \\
ACDC & \begin{tabular}[t]{@{}c@{}}+0.7\sig\\[-2.5pt]{\tiny[+0.4, +1.0]}\end{tabular} & \begin{tabular}[t]{@{}c@{}}+2.9\sig\\[-2.5pt]{\tiny[+2.3, +3.7]}\end{tabular} & \begin{tabular}[t]{@{}c@{}}+0.2\sig\\[-2.5pt]{\tiny[+0.0, +0.3]}\end{tabular} & \begin{tabular}[t]{@{}c@{}}+0.5\sig\\[-2.5pt]{\tiny[+0.4, +0.7]}\end{tabular} \\
ATLAS liver & \begin{tabular}[t]{@{}c@{}}+3.1\sig\\[-2.5pt]{\tiny[+2.1, +4.0]}\end{tabular} & \begin{tabular}[t]{@{}c@{}}+5.2\sig\\[-2.5pt]{\tiny[+4.5, +6.1]}\end{tabular} & \begin{tabular}[t]{@{}c@{}}+1.4\phantom{\sig}\\[-2.5pt]{\tiny[+0.5, +3.3]}\end{tabular} & \begin{tabular}[t]{@{}c@{}}+1.8\sig\\[-2.5pt]{\tiny[+0.8, +2.6]}\end{tabular} \\
ATLAS tumor & \begin{tabular}[t]{@{}c@{}}+3.2\phantom{\sig}\\[-2.5pt]{\tiny[$-$0.4, +7.6]}\end{tabular} & \begin{tabular}[t]{@{}c@{}}+6.8\sig\\[-2.5pt]{\tiny[+3.2, +11.3]}\end{tabular} & \begin{tabular}[t]{@{}c@{}}+1.0\phantom{\sig}\\[-2.5pt]{\tiny[$-$9.1, +5.1]}\end{tabular} & \begin{tabular}[t]{@{}c@{}}+5.2\sig\\[-2.5pt]{\tiny[+0.6, +10.8]}\end{tabular} \\
AMOS MRI & \begin{tabular}[t]{@{}c@{}}+6.6\sig\\[-2.5pt]{\tiny[+5.8, +7.8]}\end{tabular} & \begin{tabular}[t]{@{}c@{}}+6.8\sig\\[-2.5pt]{\tiny[+6.3, +7.4]}\end{tabular} & \begin{tabular}[t]{@{}c@{}}+6.1\sig\\[-2.5pt]{\tiny[+3.2, +9.4]}\end{tabular} & \begin{tabular}[t]{@{}c@{}}+4.7\sig\\[-2.5pt]{\tiny[+2.8, +7.0]}\end{tabular} \\
MM-WHS & \begin{tabular}[t]{@{}c@{}}+5.3\sig\\[-2.5pt]{\tiny[+3.4, +6.9]}\end{tabular} & \begin{tabular}[t]{@{}c@{}}+4.9\sig\\[-2.5pt]{\tiny[+3.2, +7.3]}\end{tabular} & \begin{tabular}[t]{@{}c@{}}+3.6\sig\\[-2.5pt]{\tiny[+1.2, +8.0]}\end{tabular} & \begin{tabular}[t]{@{}c@{}}+3.9\sig\\[-2.5pt]{\tiny[+0.7, +14.1]}\end{tabular} \\
Hippocampus & \begin{tabular}[t]{@{}c@{}}+0.1\sig\\[-2.5pt]{\tiny[+0.0, +0.1]}\end{tabular} & \begin{tabular}[t]{@{}c@{}}+0.1\sig\\[-2.5pt]{\tiny[+0.0, +0.1]}\end{tabular} & \begin{tabular}[t]{@{}c@{}}+0.0\sig\\[-2.5pt]{\tiny[+0.0, +0.0]}\end{tabular} & \begin{tabular}[t]{@{}c@{}}+0.0\sig\\[-2.5pt]{\tiny[+0.0, +0.0]}\end{tabular} \\
BraTS21 & \begin{tabular}[t]{@{}c@{}}+0.1\sig\\[-2.5pt]{\tiny[+0.1, +0.2]}\end{tabular} & \begin{tabular}[t]{@{}c@{}}+0.5\sig\\[-2.5pt]{\tiny[+0.4, +0.5]}\end{tabular} & \begin{tabular}[t]{@{}c@{}}+0.0\sig\\[-2.5pt]{\tiny[+0.0, +0.1]}\end{tabular} & \begin{tabular}[t]{@{}c@{}}+0.1\sig\\[-2.5pt]{\tiny[+0.1, +0.2]}\end{tabular} \\
BraTS-Africa & \begin{tabular}[t]{@{}c@{}}+0.3\phantom{\sig}\\[-2.5pt]{\tiny[$-$0.1, +0.8]}\end{tabular} & \begin{tabular}[t]{@{}c@{}}+1.2\sig\\[-2.5pt]{\tiny[+0.7, +2.3]}\end{tabular} & \begin{tabular}[t]{@{}c@{}}+0.1\phantom{\sig}\\[-2.5pt]{\tiny[$-$0.0, +0.4]}\end{tabular} & \begin{tabular}[t]{@{}c@{}}+0.4\sig\\[-2.5pt]{\tiny[+0.1, +0.7]}\end{tabular} \\
TotalSeg MRI & \begin{tabular}[t]{@{}c@{}}+9.0\sig\\[-2.5pt]{\tiny[+7.7, +10.4]}\end{tabular} & \begin{tabular}[t]{@{}c@{}}+10.5\sig\\[-2.5pt]{\tiny[+9.5, +12.5]}\end{tabular} & \begin{tabular}[t]{@{}c@{}}+6.4\sig\\[-2.5pt]{\tiny[+3.2, +14.3]}\end{tabular} & \begin{tabular}[t]{@{}c@{}}+6.5\sig\\[-2.5pt]{\tiny[+3.7, +9.4]}\end{tabular} \\
\midrule
AMOS22 & \begin{tabular}[t]{@{}c@{}}+10.6\sig\\[-2.5pt]{\tiny[+9.9, +11.6]}\end{tabular} & \begin{tabular}[t]{@{}c@{}}+16.6\sig\\[-2.5pt]{\tiny[+15.8, +17.3]}\end{tabular} & \begin{tabular}[t]{@{}c@{}}+6.4\sig\\[-2.5pt]{\tiny[+5.8, +10.0]}\end{tabular} & \begin{tabular}[t]{@{}c@{}}+7.8\sig\\[-2.5pt]{\tiny[+5.9, +9.3]}\end{tabular} \\
TotalSeg & \begin{tabular}[t]{@{}c@{}}+2.2\sig\\[-2.5pt]{\tiny[+1.8, +2.6]}\end{tabular} & \begin{tabular}[t]{@{}c@{}}+2.0\sig\\[-2.5pt]{\tiny[+1.8, +2.5]}\end{tabular} & \begin{tabular}[t]{@{}c@{}}+1.0\phantom{\sig}\\[-2.5pt]{\tiny[+0.3, +2.0]}\end{tabular} & \begin{tabular}[t]{@{}c@{}}+0.9\sig\\[-2.5pt]{\tiny[+0.5, +1.4]}\end{tabular} \\
TotalSeg 10\% & \begin{tabular}[t]{@{}c@{}}+3.5\sig\\[-2.5pt]{\tiny[+2.4, +7.0]}\end{tabular} & \begin{tabular}[t]{@{}c@{}}+3.8\sig\\[-2.5pt]{\tiny[+2.2, +5.9]}\end{tabular} & \begin{tabular}[t]{@{}c@{}}+2.1\phantom{\sig}\\[-2.5pt]{\tiny[+1.1, +3.3]}\end{tabular} & \begin{tabular}[t]{@{}c@{}}+1.2\sig\\[-2.5pt]{\tiny[+0.4, +2.8]}\end{tabular} \\
ImageCAS & \begin{tabular}[t]{@{}c@{}}+1.3\sig\\[-2.5pt]{\tiny[+1.0, +1.6]}\end{tabular} & \begin{tabular}[t]{@{}c@{}}+1.5\sig\\[-2.5pt]{\tiny[+1.3, +1.9]}\end{tabular} & \begin{tabular}[t]{@{}c@{}}+2.5\sig\\[-2.5pt]{\tiny[+1.8, +3.2]}\end{tabular} & \begin{tabular}[t]{@{}c@{}}+2.5\sig\\[-2.5pt]{\tiny[+1.7, +3.4]}\end{tabular} \\
\midrule
\rowcolor{strip}\multicolumn{5}{@{}l}{\spectre} \\
AMOS22 & \begin{tabular}[t]{@{}c@{}}+0.9\sig\\[-2.5pt]{\tiny[+0.7, +1.2]}\end{tabular} & \begin{tabular}[t]{@{}c@{}}+0.8\sig\\[-2.5pt]{\tiny[+0.6, +1.3]}\end{tabular} & \begin{tabular}[t]{@{}c@{}}+0.3\sig\\[-2.5pt]{\tiny[+0.2, +0.5]}\end{tabular} & \begin{tabular}[t]{@{}c@{}}+0.3\sig\\[-2.5pt]{\tiny[+0.1, +0.5]}\end{tabular} \\
TotalSeg & \begin{tabular}[t]{@{}c@{}}+1.3\sig\\[-2.5pt]{\tiny[+0.9, +1.7]}\end{tabular} & \begin{tabular}[t]{@{}c@{}}+2.4\sig\\[-2.5pt]{\tiny[+2.0, +2.9]}\end{tabular} & \begin{tabular}[t]{@{}c@{}}+0.4\phantom{\sig}\\[-2.5pt]{\tiny[+0.1, +0.9]}\end{tabular} & \begin{tabular}[t]{@{}c@{}}+0.3\phantom{\sig}\\[-2.5pt]{\tiny[+0.1, +0.6]}\end{tabular} \\
TotalSeg 10\% & \begin{tabular}[t]{@{}c@{}}+0.7\phantom{\sig}\\[-2.5pt]{\tiny[+0.3, +1.7]}\end{tabular} & \begin{tabular}[t]{@{}c@{}}+2.5\sig\\[-2.5pt]{\tiny[+1.7, +3.3]}\end{tabular} & \begin{tabular}[t]{@{}c@{}}+0.1\phantom{\sig}\\[-2.5pt]{\tiny[$-$0.3, +0.6]}\end{tabular} & \begin{tabular}[t]{@{}c@{}}+1.1\sig\\[-2.5pt]{\tiny[+0.4, +1.8]}\end{tabular} \\
ImageCAS & \begin{tabular}[t]{@{}c@{}}$-$0.4\sig\\[-2.5pt]{\tiny[$-$0.6, $-$0.1]}\end{tabular} & \begin{tabular}[t]{@{}c@{}}+1.4\sig\\[-2.5pt]{\tiny[+1.1, +1.7]}\end{tabular} & \begin{tabular}[t]{@{}c@{}}$-$0.3\phantom{\sig}\\[-2.5pt]{\tiny[$-$0.7, $-$0.1]}\end{tabular} & \begin{tabular}[t]{@{}c@{}}+0.8\sig\\[-2.5pt]{\tiny[+0.4, +1.1]}\end{tabular} \\
\midrule
\rowcolor{strip}\multicolumn{5}{@{}l}{\voxelfm} \\
AMOS22 & \begin{tabular}[t]{@{}c@{}}+2.3\sig\\[-2.5pt]{\tiny[+1.9, +2.4]}\end{tabular} & \begin{tabular}[t]{@{}c@{}}+2.6\sig\\[-2.5pt]{\tiny[+2.0, +3.2]}\end{tabular} & \begin{tabular}[t]{@{}c@{}}+0.9\sig\\[-2.5pt]{\tiny[+0.8, +1.4]}\end{tabular} & \begin{tabular}[t]{@{}c@{}}+0.9\sig\\[-2.5pt]{\tiny[+0.8, +1.4]}\end{tabular} \\
TotalSeg & \begin{tabular}[t]{@{}c@{}}+0.6\phantom{\sig}\\[-2.5pt]{\tiny[$-$0.1, +1.2]}\end{tabular} & \begin{tabular}[t]{@{}c@{}}+3.0\sig\\[-2.5pt]{\tiny[+2.5, +3.8]}\end{tabular} & \begin{tabular}[t]{@{}c@{}}+0.3\phantom{\sig}\\[-2.5pt]{\tiny[+0.0, +0.6]}\end{tabular} & \begin{tabular}[t]{@{}c@{}}+0.1\phantom{\sig}\\[-2.5pt]{\tiny[$-$0.1, +0.6]}\end{tabular} \\
TotalSeg 10\% & \begin{tabular}[t]{@{}c@{}}$-$1.2\phantom{\sig}\\[-2.5pt]{\tiny[$-$2.7, $-$0.6]}\end{tabular} & \begin{tabular}[t]{@{}c@{}}+3.2\sig\\[-2.5pt]{\tiny[+1.9, +4.0]}\end{tabular} & \begin{tabular}[t]{@{}c@{}}+0.2\phantom{\sig}\\[-2.5pt]{\tiny[$-$0.6, +1.0]}\end{tabular} & \begin{tabular}[t]{@{}c@{}}+0.3\phantom{\sig}\\[-2.5pt]{\tiny[$-$0.1, +1.0]}\end{tabular} \\
ImageCAS & \begin{tabular}[t]{@{}c@{}}+0.4\sig\\[-2.5pt]{\tiny[+0.2, +0.6]}\end{tabular} & \begin{tabular}[t]{@{}c@{}}+1.3\sig\\[-2.5pt]{\tiny[+1.1, +1.6]}\end{tabular} & \begin{tabular}[t]{@{}c@{}}+0.3\phantom{\sig}\\[-2.5pt]{\tiny[+0.1, +0.4]}\end{tabular} & \begin{tabular}[t]{@{}c@{}}+1.0\sig\\[-2.5pt]{\tiny[+0.6, +1.2]}\end{tabular} \\
\bottomrule
\end{tabular}}
\end{table}

\section{Per-organ results}
\label{app:organs}

\begin{figure}[!htbp]
\floatconts{fig:organs-mri}
{\caption{Per-structure Dice on TotalSegmentator MRI. Each row is one structure, ordered by
the Dice of the \nnfcnn \unet, and the two panels hold the harder and the easier half. The value at the right is the margin
of \mdc on \nnfvit over the \nnfcnn \unet. Green circles mark \mdc on the frozen
\voxforge. Structure Dice is averaged over
the cases that contain the structure, so the values differ from the case means of \tableref{tab:mri} and \tableref{tab:ct}. AMOS MRI and AMOS22 CT
are in \figureref{fig:app-organs-amos}.}}
{\includegraphics[width=0.82\linewidth]{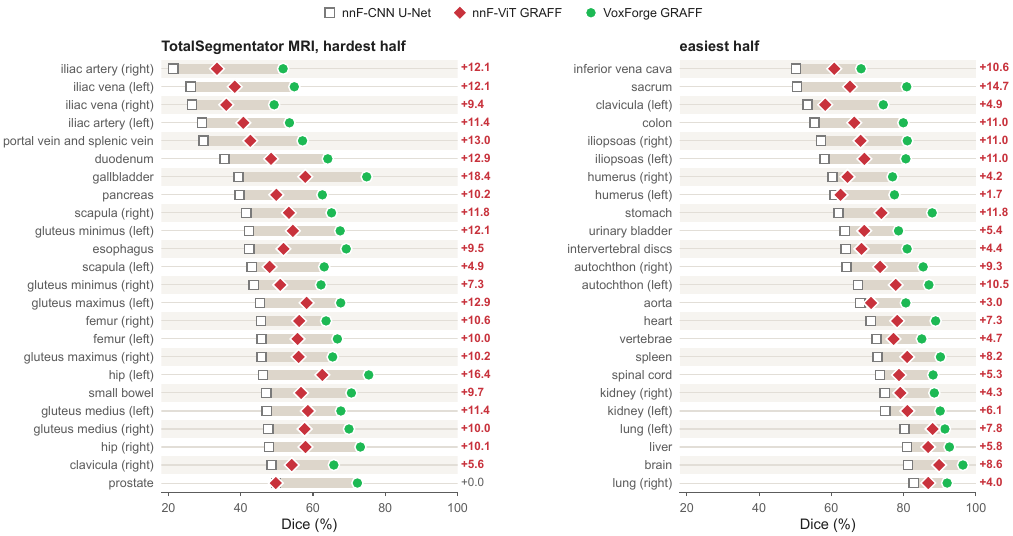}}
\end{figure}

\figureref{fig:organs-mri} resolves the TotalSegmentator MRI result of \sectionref{sec:results} by structure. \mdc on
\nnfvit is more accurate than the \nnfcnn \unet on 47 of the 48 structures and equal on the prostate, by 8.9 points on
average, and \mdc on \voxforge is more accurate
than \mdc on \nnfvit on all 48, by 11.9 points on average. On AMOS MRI \voxforge leads \nnfvit on all 13 organs and on
AMOS22 CT on 13 of 15. \figureref{fig:app-organs-amos}
compares the abdominal organs of AMOS MRI and AMOS22 CT.

\begin{figure}[!htbp]
\floatconts{fig:app-organs-amos}
{\caption{Per-organ Dice on AMOS MRI (five folds pooled) and AMOS22 CT, with the organs of both in one order. Layout as in \figureref{fig:organs-mri}. AMOS MRI has no bladder and prostate or uterus labels.}}
{\includegraphics[width=0.82\linewidth]{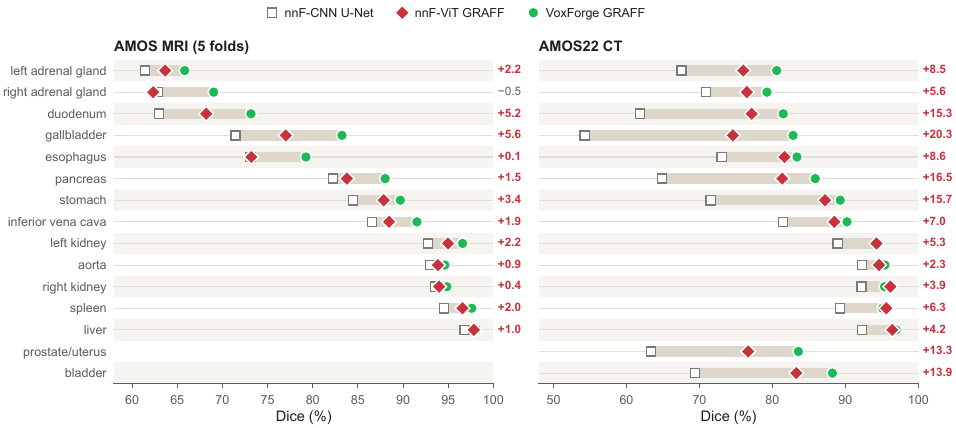}}
\end{figure}

\end{document}